\documentclass[10pt,twocolumn,letterpaper]{article}
\usepackage[pagenumbers]{wacv}

\definecolor{wacvblue}{rgb}{0.21,0.49,0.74}
\usepackage[pagebackref,breaklinks,colorlinks,allcolors=wacvblue]{hyperref}

\usepackage{amsmath,amsfonts,bm}
\usepackage{xspace}

\def\eqref#1{equation~\ref{#1}}

\def\1{\bm{1}}

\def\vmu{{\bm{\mu}}}

\def\ve{{\bm{e}}}

\def\vr{{\bm{r}}}

\def\vx{{\bm{x}}}

\def\evsigma{{\sigma}}

\def\eve{{e}}

\def\mE{{\bm{E}}}

\def\mI{{\bm{I}}}

\def\mM{{\bm{M}}}

\def\mX{{\bm{X}}}

\def\mSigma{{\bm{\Sigma}}}

\DeclareMathAlphabet{\mathsfit}{\encodingdefault}{\sfdefault}{m}{sl}
\SetMathAlphabet{\mathsfit}{bold}{\encodingdefault}{\sfdefault}{bx}{n}

\usepackage{upgreek} 

\renewcommand{\mI}{\mathbf{I}}
\renewcommand{\mSigma}{\mathbf{\Sigma}}
\renewcommand{\mE}{\mathbf{E}}
\renewcommand{\mM}{\mathbf{M}}

\renewcommand{\vmu}{\mathbf{\mu}}
\renewcommand{\vr}{\mathbf{r}}
\renewcommand{\ve}{\mathbf{e}}
\renewcommand{\vx}{\mathbf{x}}

\renewcommand{\eg}{\textit{e.g.},\xspace}
\renewcommand{\ie}{\textit{i.e.},\xspace}
\renewcommand{\cf}{\textit{cf.}\xspace}

\newcommand{\diff}{\mathop{}\!\mathrm{d}}

\newcommand{\gausidx}{i}
\newcommand{\gtidx}{v}
\newcommand{\layer}{l}

\newcommand{\radfield}{\evsigma}

\newcommand{\gt}[1][\gtidx]{\mI_{#1}}
\newcommand{\gtgeom}[1][\gtidx]{\Gamma_{#1}}
\newcommand{\pred}[1][\gtidx]{\hat{\mI}_{#1}}
\newcommand{\gaus}[1][\gausidx]{\mathcal{G}_{#1}}
\newcommand{\mean}[1][\gausidx]{\vmu_{#1}}
\newcommand{\cov}[1][\gausidx]{\mSigma_{#1}}
\newcommand{\ampl}[1][\gausidx]{\alpha_{#1}}
\newcommand{\ray}{\vr}

\newcommand{\err}[1][\gtidx]{\ve_{#1}}
\newcommand{\Err}{\mE}
\newcommand{\eerr}[1][\gausidx]{\eve_{#1}}
\newcommand{\mask}{\mM}
\newcommand{\smErr}{\widetilde{\mE}}
\newcommand{\lossv}{\mathcal{L}_{\textnormal{total}}}

\usepackage{colortbl} 
\usepackage{xcolor} 
\usepackage{booktabs} 
\usepackage{multirow} 
\usepackage{makecell} 
\usepackage[capitalize]{cleveref}
\usepackage[accsupp]{axessibility}  

\definecolor{gold}{RGB}{255, 215, 0} 
\definecolor{silver}{RGB}{192, 192, 192} 
\definecolor{bronze}{RGB}{205, 127, 50} 
\definecolor{lightred}{RGB}{255,0,0} 
\definecolor{lightorange}{RGB}{255,165,0} 
\definecolor{lightyellow}{RGB}{255,255,0} 
\newcommand{\splitscore}[2]{#1 \textcolor{gray!70}{/ #2}} 

\title{Layer-Based Gaussian Splatting with 3D Error Guidance \\ for Sparse-View CT Reconstruction}

\author{Artem Merinov$^{1,*}$ \quad Xia Li$^{2}$ \quad Alessandro Torcinovich$^{1,3}$ \quad Oswald Lanz$^{1}$\\[1ex]
$^{1}$Free University of Bozen-Bolzano, Italy \quad $^{2}$Shanghai Jiao Tong University, China\\
$^{3}$ETH Zurich, Switzerland\\
{\tt\small \{amerinov, alessandro.torcinovich, oswald.lanz\}@unibz.it \quad xia.li@sjtu.edu.cn}
}

\begin{document}
\maketitle

\begingroup
\renewcommand{\thefootnote}{\fnsymbol{footnote}}
\footnotetext[1]{Corresponding author}
\endgroup

\begin{abstract}
This work presents a geometry-aware, layer-based Gaussian Splatting approach for sparse-view CT reconstruction. Existing Gaussian-based methods typically rely on a single dense initialization followed by local refinement through 2D projection gradients and density control. However, in sparse-view settings, this 2D supervisory signal is under-determined, often leading to 3D structural misalignment and overfitting to observed views. To address this, we propose an additive reconstruction approach that progressively builds the volumetric representation through successive layers of Gaussian primitives, imposing a coarse-to-fine structural bias. By leveraging the known scanner geometry, we back-project 2D residuals to reconstruct a 3D error-field, providing direct structural guidance for both the placement of new primitives and the fusion of redundant ones. This process acts as an adaptive importance sampling mechanism in 3D space, directing model capacity to regions with high error. We evaluate our approach on sparse-view computed tomography reconstruction tasks, demonstrating improved performance over existing methods.
\end{abstract}    
\section{Introduction}
\label{sec:intro}

Computed Tomography (CT) enables non-destructive inspection of internal structures of objects across various domains, \eg industrial quality control and medical diagnostics \cite{kak2001principles, herman2009fundamentals}. However, it faces a fundamental trade-off: dense acquisitions produce detailed reconstructions at the cost of longer scan times and higher radiation dose. To address this, recent research has focused on sparse-view CT reconstruction \cite{shen2022nerp, li20253dgrct, zha2022naf, xie2025acind, cai2024saxnerf, zha2024r2gaussian}, which aims to perform accurate reconstruction from minimal projection data.

3D Gaussian Splatting (3DGS) \cite{kerbl3Dgaussians} was first introduced as an explicit scene representation for novel view synthesis under natural lighting conditions, and was later adapted for CT reconstruction \cite{cai2024xgaussian, zha2024r2gaussian, wang2025xfield}. A fundamental aspect of the 3DGS model is how Gaussians are introduced and positioned. Current approaches typically rely on a single, dense initialization of primitives, refined throughout optimization by a densification strategy guided by accumulated 2D projection gradients. This design is problematic in sparse-view settings. First, all primitives are introduced at once, their scales set by a static local-density heuristic, so fine-grained detail is fitted from the very beginning of optimization. With few views, this premature fitting produces structural misalignment that later optimization cannot undo. Second, the refinement is local, since density control splits or clones primitives only in the immediate vicinity of their parents. Third, the supervisory signal is indirect: a 2D projection gradient indicates that refinement is needed but does not specify the 3D location of the error. Together, the absence of a coarse-to-fine schedule and the lack of direct 3D guidance lead to overfitting observed views, producing artifacts in unobserved regions.

\begin{figure}[!tp]
    \centering
    \includegraphics[width=\linewidth]{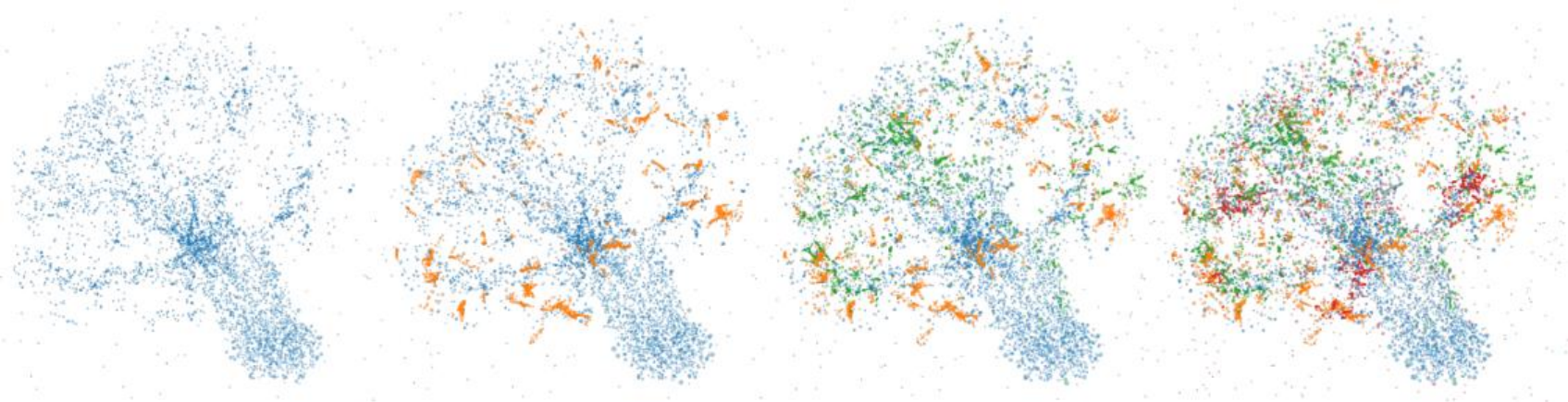}
    \caption{Overview of the layer-based approach. The volume (broccoli) is progressively reconstructed by adding new layers of Gaussians, each focusing on residual errors left by previous layers. Colors depict Gaussian centers per layer \textcolor{SkyBlue}{1}, \textcolor{orange}{2}, \textcolor{JungleGreen}{3}, and \textcolor{red}{4}.}
    \label{fig:pointcloud_layers}
\end{figure}

In this work, we propose, instead, a layered, coarse-to-fine reconstruction approach (\textit{cf.} Figure~\ref{fig:pointcloud_layers}). In this formulation, a \emph{layer}\begingroup\renewcommand{\thefootnote}{\fnsymbol{footnote}}\footnote[2]{The term ``layer'' here is borrowed from the Computer Graphics field.}\endgroup refers to a new set of Gaussians added to the model at a specific stage to capture finer details. The process begins with a coarse-grained layer that captures the basic shape of the object. After training, a new layer is added, with Gaussians initialized at progressively smaller scales and lower densities. This layered schedule is the core of our approach: it imposes a coarse-to-fine structural bias, where early layers establish the broad geometry, while later layers refine finer details. This is essential in sparse-view settings, where premature fitting of fine-grained details to few views leads to structural misalignment. Within this schedule, an explicit signed 3D error map, reconstructed from the 2D view residuals, provides complementary guidance. First, it refines the placement of each new layer toward regions with remaining errors. Second, it adjusts the model's representational capacity: positive errors indicate \emph{under-represented} regions that require new Gaussians to increase density, whereas negative errors denote \emph{over-represented} regions where nearby Gaussians are fused.

The design is conceptually inspired by the coarse-to-fine approach \cite{tanimoto1975hierarchical,burt1983laplacian}, used in 3D reconstruction tasks \cite{gu2020cascade,yi2020pyramid,wang2021patchmatchnet,barron2021mipnerf,yu2021plenoctrees,kerbl2024hier}, and by the principle of iterative residual fitting. At its core is the idea that learning a corrective update to an existing representation is a more effective optimization strategy than learning the entire transformation from scratch. This principle empowers successful methods across different fields, including ensemble techniques such as Boosting \cite{freund1997adaboost,friedman2001gradientboosting}, and deep learning architectures such as Residual Networks \cite{he2016resnet}. Similarly, each new layer in our method corrects the residual errors left by the previous ones.

The main contributions of this work can be summarized as follows:
\textbf{(a)} we introduce a \textit{structured, layer-based} approach that frames 3DGS reconstruction as an iterative residual fitting problem. Unlike standard local splitting strategies or rigid spatial partitioning, we employ a \emph{holistic, non-rigid hierarchy} where new layers of primitives are globally initialized and jointly optimized to correct errors left by previous layers. By imposing a coarse-to-fine structural bias, this design prevents the premature fitting of fine-grained details that leads to overfitting to individual sparse views; \textbf{(b)} to complement this schedule, we propose a \emph{3D error-driven guidance strategy} that exploits the known scanner geometry to reconstruct an explicit volumetric error map. This map provides direct structural guidance in 3D space that enables distinct mechanisms for both \emph{densification} (adding primitives in under-represented regions) and a novel concept of \emph{sparsification} (fusing primitives in over-represented regions); \textbf{(c)} we demonstrate, with a series of experimental evaluations, that our method achieves state-of-the-art performance among per-scene optimization methods on the sparse-view CT reconstruction task.

\section{Related work}

\subsection{Traditional Reconstruction}

The foundational task in computed tomography, specifically for cone-beam CT, is the reconstruction of a volume from its 2D projections, a process framed as the inverse Radon transform \cite{kak2001principles}. Traditional methods to solve this problem fall into two main categories: analytical and iterative. The filtered backprojection algorithm FDK~\cite{feldkamp1984conebeam} remains the standard analytical method for cone-beam CT reconstruction due to its computational efficiency and simplicity. Iterative methods, including CGLS~\cite{bjorck1996cgls}, SART~\cite{andersen1984sart}, SART-TV~\cite{jia2011sarttv}, and ASD-POCS~\cite{sidky2008asdpocs}, formulate reconstruction as an optimization problem, aiming to recover a volume that best explains the measured projections. However, traditional methods assume dense and high-quality projections. In sparse-view or noisy settings, they often produce artifacts and noise that reduce reconstruction accuracy.

\subsection{Continuous Representation}

To address these limitations, recent self-supervised methods model the volume as a continuous field, using implicit neural representations~\cite{mildenhall2020nerf,sitzmann2020implicit} or explicit 3D Gaussian primitives~\cite{kerbl3Dgaussians}. Two-stage approaches such as X-Gaussian~\cite{cai2024xgaussian} synthesize novel projections to augment the sparse input, which are then reconstructed with classical solvers. End-to-end approaches instead optimize the volume directly from the sparse projections, using implicit~\cite{zha2022naf,shen2022nerp,cai2024saxnerf,xie2025acind} or explicit Gaussian representations~\cite{zha2024r2gaussian,li20253dgrct,wang2025xfield}, the latter achieving state-of-the-art performance among per-scene methods. These Gaussian-based methods differ mainly in how projections are rendered: 3DGR-CT~\cite{li20253dgrct} voxelizes the Gaussian field into a 3D grid and applies a differentiable CT projector, whereas R$^2$-Gaussian~\cite{zha2024r2gaussian} renders projections with a custom radiative rasterizer, using voxelization for total variation regularization and to obtain the final volume. Our work builds upon this explicit, end-to-end paradigm, introducing a coarse-to-fine, layer-based construction refined by volumetric error guidance.

\subsection{Learned-Prior Reconstruction}

In contrast to per-scene methods, another line of work learns priors from large CT datasets, using supervised networks such as DIF-Net~\cite{lin2023learningdeepintensityfield} or generative diffusion models~\cite{shi2026dm4ct}. These methods benefit from knowledge accumulated over many scans, but depend on a large training corpus, and their accuracy may degrade when the target scan differs from the training data, \eg in its scanner or acquisition setup~\cite{shi2026dm4ct}.

\subsection{Hierarchical Representation}  

To improve computational efficiency and scalability, a common strategy is to structure the 
representation hierarchically. A prevalent approach involves spatial partitioning, where the 
scene is divided into independent sub-units. Prior work has employed multi-resolution feature 
grids to accelerate training \cite{muller2022instantngp,zha2022naf}, adaptive tree structures 
such as octrees \cite{martel2021acorn,ruckert2022neat} or discrete structural primitives 
\cite{lu2024scaffoldgs,shen2025lodgs} to dynamically allocate model capacity. Other hierarchical 
designs include training pyramids of models for scale-aware rendering \cite{turki2023pynerf} and 
dividing the scene into spatial chunks for large-scale environments 
\cite{kerbl2024hier,kulhanek2025lodge}.

While effective for dense inputs, these approaches typically lock primitives to their assigned 
subunits and optimize them independently. This is often suboptimal in sparse-view CT: (i) many local cells receive a signal that is too sparse, leading to inconsistent solutions at cell boundaries, and (ii) fixed subdivision rules cannot easily recover from an incorrect initial partitioning. In contrast, our work adopts a holistic, non-rigid hierarchy induced by residuals rather than a predefined structure. 

\section{Methodology}
A CT scan is the representation of an object (volume) through its \emph{radiodensity field} $\radfield(\vx): \mathbb{R}^3 \rightarrow [0, 1]$ \footnote{The radiodensity may have a different codomain, based on the application.}, associating with each coordinate $\vx$ of the scanned volume an X-ray attenuation value representing the internal structure of the object. The primary goal of CT reconstruction is to recover the volume's radiodensity field leveraging a set of spatially localized 2D projections $\{(\gt, \gtgeom)\}_{\gtidx = 1}^V$ as the supervised signal. Each projection $\gt: \mathbb{R}^{d_1 \times d_2} \rightarrow \mathbb{R}_{\ge 0}$ is a 2D X-ray image acquired from a specific viewpoint $v$. The geometry information $\gtgeom$ specifies the acquisition parameters of the cone-beam scanner, including the source-to-detector distance, projection angle, detector pixel size, and more. The task consists, then, of devising a suitable representation of the volume whose projections taken from the same viewpoints coincide with the original projections. Our approach represents the volume leveraging a 3D Gaussian Splatting model, where a set of Gaussian primitives models the tomographic data reconstruction. Instead of training all the Gaussians at once, in our approach, we define a hierarchical representation where the Gaussians are divided into layers. New layers are progressively included and fit to the representation to mitigate the error left ``unmodeled'' by previous ones. In the following, we describe our proposed methodology to perform reconstruction. 

\subsection{3D Gaussian representation for X-ray imaging}
A popular approach to CT reconstruction represents the volume through a collection of Gaussian primitives $\{\gaus[\gausidx]\}_{\gausidx = 1}^N$. Each primitive $\gaus[\gausidx]$ defines a localized distribution in space, which is geometrically described by a center position $\mean[\gausidx] \in \mathbb{R}^3$ and a covariance matrix $\cov[\gausidx] \in \mathbb{R}^{3 \times 3}_{ \succeq 0}$, controlling its shape and orientation: 
\begin{equation}\label{eq:gaussian}
    \gaus[\gausidx](\vx; \mean[\gausidx], \cov[\gausidx]) \propto 
    \exp\Big\{ -\frac{1}{2} (\vx - \mean[\gausidx])^\top \cov[\gausidx]^{-1} (\vx - \mean[\gausidx]) \Big\}.
\end{equation}
The radiodensity field $\radfield(\vx)$ is then modeled as a linear combination of $N$ Gaussians, each scaled by a corresponding central density parameter $\alpha_i \in [0,1]$:
\begin{equation}\label{eq:total_density}
    \radfield(\vx) = \sum_{\gausidx=1}^N \ampl[\gausidx] \, \gaus[\gausidx](\vx; \mean[\gausidx], \cov[\gausidx])
\end{equation}
The model is therefore parameterised by $(\ampl[\gausidx], \mean[\gausidx], \cov[\gausidx])_{\gausidx=1}^N$. To train these parameters, the 3D radiodensity field must be rendered into 2D projections that can be compared with the ground truth. This rendering process simulates the physics of X-ray imaging, which follows the Beer-Lambert law \cite{kak2001principles}. Specifically, the value of each pixel in a projection image corresponds to the line integral of the radiodensity field along the ray traced from the X-ray source to that pixel. For a single ray $\ray(t)$, the projected value $\mathcal{I}(\ray)$ is given by:
\begin{equation}\label{eq:ray_integral}
\begin{split}
\mathcal{I}(\ray)
&= \int_{\ray} \radfield(\vx)\,\diff t
 = \int_{\ray} \sum_{\gausidx=1}^N
\ampl[\gausidx]\,
\gaus[\gausidx](\vx;\mean[\gausidx],\cov[\gausidx])\,\diff t \\
&= \sum_{\gausidx=1}^N \ampl[\gausidx]
\int_{\ray}\gaus[\gausidx](\vx;\mean[\gausidx],\cov[\gausidx])\,\diff t .
\end{split}
\end{equation}
While the line integral defines the physical process, its direct computation is inefficient. Therefore, we employ a differentiable rasterization approach based on the principles of splatting \cite{zwicker2001ewa, kerbl3Dgaussians}. Specifically, we adopt the rasterization logic from the R$^2$-Gaussian framework \cite{zha2024r2gaussian}, designed for tomographic reconstruction. In this method, each 3D Gaussian is projected onto the 2D detector plane, and the final pixel values are computed by summing the contributions of these projected 2D Gaussians. This process yields a fully differentiable rendered projection, $\pred$, which can be compared to the ground truth image $\gt$ for optimization.

\subsection{Layer-based approach}
\begin{figure*}[!tp]
    \centering
    \includegraphics[width=0.9\textwidth]{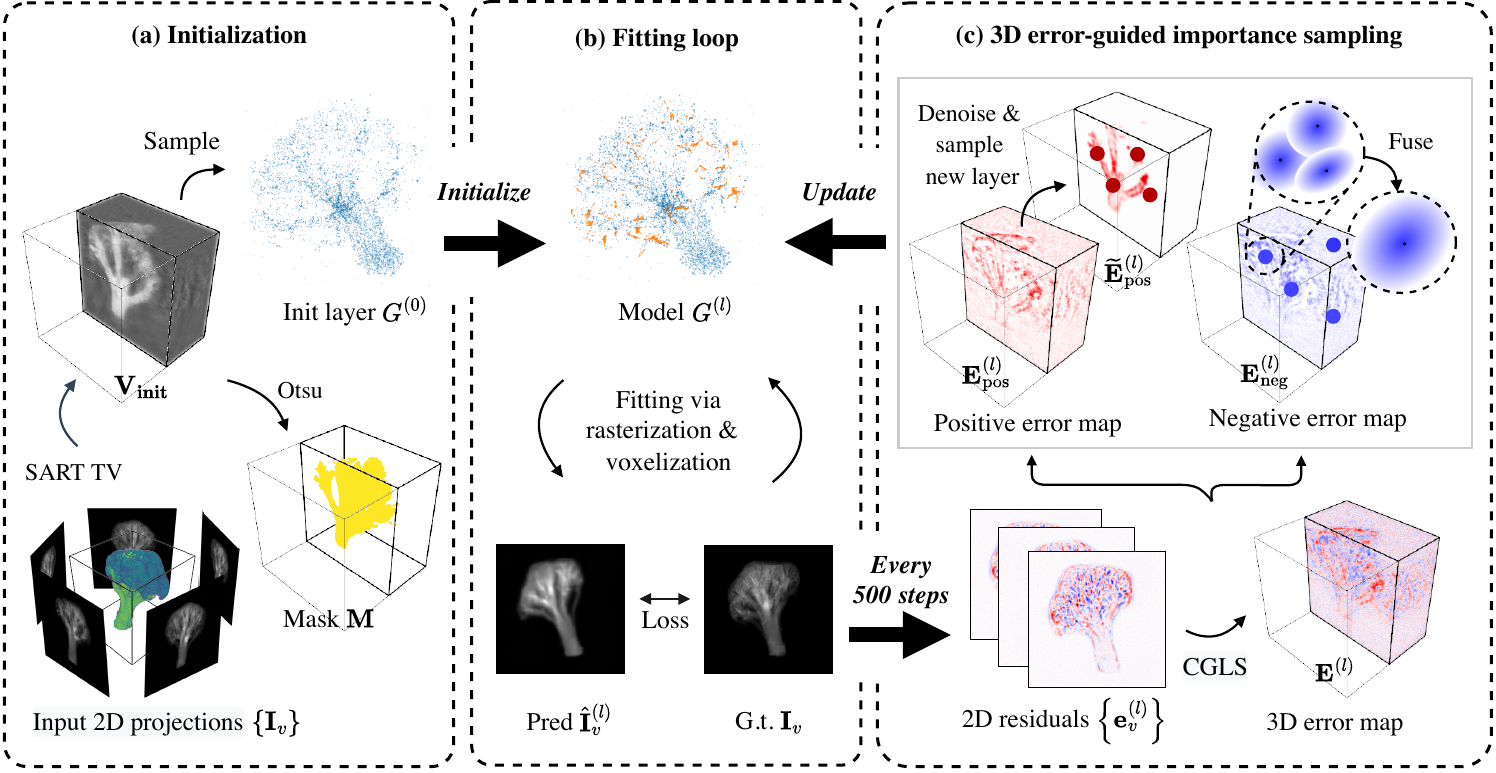}
    \caption{Overview of the layer-based reconstruction pipeline. (a) A classical solver generates an initial volume to guide the sampling of the first Gaussian layer and to compute an object mask. (b) The iterative loop renders the current set of Gaussians via rasterization and voxelization to produce predicted projection images, which are compared with the ground truth to compute residual maps. (c) These residuals are reconstructed into a 3D volumetric error map, which guides an importance sampling strategy: positive-error regions are sampled for densification (adding a new layer of Gaussians), while negative-error regions are sampled for sparsification (fusing existing Gaussians). The properties of the new Gaussians are adaptively initialized based on the local error magnitude and the current model state.}
    \label{fig:schema2}
\end{figure*}
Our reconstruction strategy adopts a layered architecture, whose pipeline is illustrated in detail in~\cref{fig:schema2}. The process begins by initializing a base layer of Gaussians, $G^{(0)}$, by sampling from an initial volume created with a classical reconstruction method. At each subsequent layer $\layer \ge 1$, a new set of $N_\ell$ primitives is introduced and added to the cumulative model from all previous layers, $G^{(\layer-1)}$. The updated model is formed by the union $G^{(\layer)} = G^{(\layer-1)} \cup \{\gaus[j]^{(\layer)}\}_{j=1}^{N_\ell}$, where the newly added Gaussians, $\{\gaus[j]^{(\layer)}\}_{j=1}^{N_\ell}$, are strategically placed to correct the residual error left uncorrected by the previously optimized layers in $G^{(\layer-1)}$.

\paragraph{3D error reconstruction} Let $\pred^{(\layer)}$ denote the rendered projection obtained with the first $\layer$ layers. We can then quantify the error of such representation as $\err^{(\layer)} = \gt - \pred^{(\layer)}$. Notably, instead of directly optimizing the Gaussian positions in the 2D projection space, we use the residual maps $\err^{(\layer)}$ from different views to solve an inverse problem, yielding a 3D volumetric error map $\mathbf{E}^{(l)}(\mathbf{x}) = \mathcal{R}^{-1} ( \{(\mathbf{e}_v^{(l)}, \gtgeom)\}_{v=1}^V )$, where $\mathcal{R}^{-1}$ is a tomographic reconstruction operator that back-projects the 2D residuals into the 3D volume. Since $\Err^{(\layer)}(\vx)$ represents signed reconstruction residuals, it must capture both positive and negative values. Therefore, the error reconstruction should be performed using unconstrained tomographic solvers that do not enforce non-negativity. Various iterative algorithms can be employed for this purpose. For example, CGLS \cite{bjorck1996cgls} is unconstrained by design and computationally efficient for repeated use within the iterative refinement loop. 

\paragraph{Sampling procedure} To guide the model's refinement, we first decompose the signed 3D residual error volume into its positive $\Err_{\text{pos}}^{(\layer)}$ and negative $\Err_{\text{neg}}^{(\layer)}$ components. We then independently sample locations from each component using the Gumbel-Max trick \cite{gumbel1958statistics}, which guides the densification and sparsification mechanisms (\cf~\cref{fig:schema2}). Sampled locations are chosen proportionally to the error magnitude of the residual, focusing updates on the regions with the largest errors. Details on the error-guided Gumbel sampling procedure are provided in the supplementary material (Sec.~B). Based on the sign of the residual at the sampled locations, two complementary updates are performed. Positive error regions indicate \textit{density under-representation}, where the model lacks sufficient capacity. We densify these regions by placing new Gaussian primitives, enriching the scene with finer detail. Negative error regions reveal \textit{density over-representation}, where Gaussians contribute excessive density. In these areas, we reduce density through local fusion, merging nearby Gaussians into a single, less dense primitive. This acts as a form of regularization by reallocating capacity and reducing geometric redundancy. In the following, we describe both operations in detail.

\paragraph{Layered densification} In case of a location associated with positive error, we densify the representation by inserting a new Gaussian primitive $\gaus^{(\layer)}$. Its density $\alpha_{i,\text{new}}^{(\layer)}$ is initialized proportionally to the local residual $e_{i, \text{pos}}^{(\layer)} = \Err_{\text{pos}}^{(\layer)}(\vx_{\gausidx})$ evaluated at the sampled location $\vx_{\gausidx}$ drawn from the positive 3D error map, using a scaling coefficient $\eta$:

\begin{equation}\label{eq:init_density_densification}
    \alpha_{i,\text{new}}^{(\layer)} = \eta \, e_{i, \text{pos}}^{(\layer)}.
\end{equation}

The initial size of new Gaussians is set to a fraction of the average scale of all existing primitives present in the model. This enforces a coarse-to-fine refinement strategy: as the model's average scale naturally decreases with each layer, new primitives are born progressively smaller, ensuring they are dedicated to capturing finer details.

\paragraph{Layered sparsification} In case of a location associated with negative error, we identify regions of density over-representation. While these residuals could theoretically be corrected by introducing Gaussians with negative weights, such an approach is inconsistent with the physics of X-ray attenuation, since the radiodensity field $\radfield(\vx)$ must remain non-negative. Instead, we handle these regions by sampling a set of points to serve as fusion centers. At each center $\vx_{\gausidx}$, we fuse $\mathcal{N}_\varepsilon(\gausidx)$ Gaussians within a small neighborhood $\varepsilon$ into a single primitive. The density of the fused Gaussian $\alpha_{i,\text{fuse}}^{(\layer)}$ is computed by summing neighbor densities and subtracting a correction term in absolute value proportional to the residual magnitude $e_{i, \text{neg}}^{(\layer)} = \Err_{\text{neg}}^{(\layer)}(\vx_{\gausidx})$, controlled by a scaling coefficient $\zeta$:

\begin{equation}\label{eq:init_density_sparsification}
    \alpha_{i,\text{fuse}}^{(\layer)} = \Bigl( \sum\nolimits_{j \in \mathcal{N}_\varepsilon(\gausidx)} \alpha_j^{(\layer - 1)} \Bigr) - \zeta \, \bigl| e_{i, \text{neg}}^{(\layer)} \bigr|.
\end{equation}

Other properties are aggregated based on neighbor density: position and scale are computed via a weighted average, rotation is inherited from the most opaque neighbor. This ensures the fused primitive represents the dominant local structure while avoiding the complexities of rotational averaging.

\subsection{Training}
Guided by this 3D error map, we add a new layer of Gaussian primitives, $\mathcal{G}^{(l+1)}$, strategically placed within high-error regions. After that, the updated model is jointly optimized to minimize the reconstruction error using a differentiable projection-domain loss function $\lossv$. We compute the loss and update our model on a per-view basis, progressively selecting them in random order.

The total loss $\lossv$ comprises a photometric $\mathcal{L}_1$ and a structural fidelity $\mathcal{L}_{\text{SSIM}}$ term. Similar to~\cite{zha2024r2gaussian}, we incorporate a 3D total variation $\mathcal{L}_{\text{TV}}$ regularization term applied to randomly sampled volumetric patches. This term imposes a smoothness prior by penalizing high-frequency variations in the radiodensity field:

\begin{equation}
\begin{aligned}
\lossv(\gt, \pred^{(\layer)})
&= \mathcal{L}_1(\gt, \pred^{(\layer)})
+ \lambda_{\text{SSIM}} \,
\mathcal{L}_{\text{SSIM}}(\gt, \pred^{(\layer)}) \\
& + \lambda_{\text{TV}} \,
\mathcal{L}_{\text{TV}}(\mX_p; G^{(l)}).
\end{aligned}
\label{eq:training_loss}
\end{equation}
where $\lambda_{\text{SSIM}}$ and $\lambda_{\text{TV}}$ are two hyperparameters, and $\mX_p$ is a 3D patch randomly sampled from the current model $G^{(l)}$ used to compute the total variation loss.

\section{Experiments}
In this section, we describe the experimental setup used to assess the performance of our method and discuss the results we have obtained. Additionally, we conduct several ablation studies to gain additional insight into the motivation behind the reported performance. 

\subsection{Experimental settings}

\paragraph{Dataset} Following~\cite{cai2024xgaussian, zha2024r2gaussian}, we conduct experiments on both synthetic and real-world datasets covering a wide variety of object types. In total, our dataset contains 23 scenes. The synthetic dataset consists of 3D volumes from diverse categories, \eg medical, food, and everyday objects, and includes scenes from the public X3D dataset~\cite{cai2024saxnerf}. We use the TIGRE toolbox~\cite{biguri2016tigre} to generate sparse-view cone-beam X-ray projections, simulating realistic imaging conditions by incorporating Compton scatter and electronic noise. The real-world dataset includes scans of walnut, seashell, and pine. We treat the fully reconstructed high-resolution volumes of these objects as ground truth; for 25 views we use the original measured projections, while for 5, 10, and 15 views we re-simulate projections from these volumes using the same pipeline as for the synthetic dataset.

\newcommand{\std}[1]{{\scriptsize$\pm$#1}}
\newcommand{\errstd}[1]{\,\raisebox{0.4ex}{\tiny$\pm$#1}}

\begin{table*}[t]
\caption{Quantitative comparison on the 3D reconstruction across 5, 10, 15, and 25 views. Metrics are averaged across scans and reported as mean $\pm$ standard deviation over 5 runs (view-angle offset sampling / random-seed variation). Colors mark \colorbox{lightred!20}{1st}, \colorbox{lightorange!20}{2nd}, \colorbox{lightyellow!20}{3rd} rank.}

\label{tab:comparison_rec}
\begin{center}
\footnotesize
\setlength{\tabcolsep}{3pt}
\begin{tabular}{l 
                c c c   
                c c c   
                c c c   
                c c c}  
    \toprule
    \multirow{2}{*}{Methods} 
    & \multicolumn{3}{c}{5 views} 
    & \multicolumn{3}{c}{10 views} 
    & \multicolumn{3}{c}{15 views} 
    & \multicolumn{3}{c}{25 views} \\
    \cmidrule(lr){2-4} \cmidrule(lr){5-7} \cmidrule(lr){8-10} \cmidrule(lr){11-13}
     & PSNR\(\uparrow\) & SSIM\(\uparrow\) & Time\(\downarrow\)
     & PSNR\(\uparrow\) & SSIM\(\uparrow\) & Time\(\downarrow\)
     & PSNR\(\uparrow\) & SSIM\(\uparrow\) & Time\(\downarrow\)
     & PSNR\(\uparrow\) & SSIM\(\uparrow\) & Time\(\downarrow\) \\
    
    \midrule
    \multicolumn{13}{c}{Real dataset} \\ 
    \midrule
    
    FDK \cite{feldkamp1984conebeam}            & 14.80\errstd{0.07} & 0.068\errstd{0.003} & -- & 
                     17.81\errstd{0.06} & 0.107\errstd{0.002} & -- & 
                     19.40\errstd{0.05} & 0.141\errstd{0.002} & -- & 
                     23.30\errstd{0.04} & 0.335\errstd{0.001} & -- \\

    CGLS \cite{bjorck1996cgls}           & 24.57\errstd{0.01} & 0.553\errstd{0.004} & 0.7s & 
                     26.22\errstd{0.01} & 0.590\errstd{0.003} & 0.7s & 
                     27.17\errstd{0.01} & 0.612\errstd{0.001} & 0.8s & 
                     28.26\errstd{0.00} & 0.673\errstd{0.001} & 0.9s \\

    SART \cite{andersen1984sart}           & 25.80\errstd{0.04} & 0.648\errstd{0.001} & 6.1s & 
                     28.18\errstd{0.02} & 0.697\errstd{0.001} & 11.0s & 
                     29.60\errstd{0.02} & 0.722\errstd{0.001} & 16.0s & 
                     31.52\errstd{0.01} & 0.790\errstd{0.001} & 26.0s \\

    SART-TV \cite{jia2011sarttv}        & 26.57\errstd{0.06} & 0.718\errstd{0.001} & 33.0s & 
                     29.61\errstd{0.06} & 0.794\errstd{0.001} & 54.7s & 
                     31.23\errstd{0.09} & 0.828\errstd{0.003} & 1.3m & 
                     \cellcolor{lightyellow!20}{32.89}\errstd{0.06} & \cellcolor{lightyellow!20}{0.836}\errstd{0.002} & 2.1m \\

    ASD-POCS \cite{sidky2008asdpocs}       & 26.57\errstd{0.06} & 0.709\errstd{0.001} & 43.8s & 
                     29.78\errstd{0.05} & 0.788\errstd{0.001} & 53.9s & 
                     31.59\errstd{0.03} & 0.827\errstd{0.001} & 57.9s & 
                     32.38\errstd{0.02} & 0.826\errstd{0.000} & 2.1m \\

    NAF \cite{zha2022naf}            & \cellcolor{lightorange!20}{27.84}\errstd{0.10} & \cellcolor{lightorange!20}{0.797}\errstd{0.002} & 1.2m & 
                     \cellcolor{lightorange!20}{32.37}\errstd{0.06} & \cellcolor{lightorange!20}{0.861}\errstd{0.002} & 2.3m & 
                     \cellcolor{lightyellow!20}{34.02}\errstd{0.04} & \cellcolor{lightorange!20}{0.878}\errstd{0.000} & 3.5m & 
                     32.82\errstd{0.05} & 0.784\errstd{0.001} & 6.8m \\
    
    SAX-Nerf \cite{cai2024saxnerf}       & 27.07\errstd{0.09} & \cellcolor{lightyellow!20}{0.754}\errstd{0.001} & 32.3m & 
                     \cellcolor{lightyellow!20}{32.01}\errstd{0.07} & \cellcolor{lightyellow!20}{0.834}\errstd{0.002} & 38.8m & 
                     33.86\errstd{0.05} & \cellcolor{lightyellow!20}{0.858}\errstd{0.002} & 45.3m & 
                     32.01\errstd{0.30} & 0.794\errstd{0.006} & 65.2m \\

    3DGR-CT \cite{li20253dgrct}       & 23.52\errstd{0.40} & 0.726\errstd{0.003} & 2.0h & 
                 28.35\errstd{0.27} & 0.810\errstd{0.003} & 2.0h & 
                 31.20\errstd{0.05} & 0.845\errstd{0.000} & 2.0h & 
                 29.91\errstd{0.08} & 0.793\errstd{0.000} & 2.0h \\

    R$^{2}$-Gaussian \cite{zha2024r2gaussian}    & \cellcolor{lightyellow!20}{27.19}\errstd{0.05} & 0.714\errstd{0.002} & 4.3m & 
                     31.94\errstd{0.10} & 0.812\errstd{0.002} & 4.7m & 
                     \cellcolor{lightorange!20}{34.50}\errstd{0.07} & 0.855\errstd{0.002} & 4.9m & 
                     \cellcolor{lightorange!20}{35.45}\errstd{0.01} & \cellcolor{lightorange!20}{0.842}\errstd{0.000} & 7.3m \\

    \textbf{Ours}  & \cellcolor{lightred!20}{28.70}\errstd{0.07} & \cellcolor{lightred!20}{0.825}\errstd{0.002} & 5.5m & 
             \cellcolor{lightred!20}{33.60}\errstd{0.06} & \cellcolor{lightred!20}{0.891}\errstd{0.001} & 6.5m & 
             \cellcolor{lightred!20}{35.54}\errstd{0.04} & \cellcolor{lightred!20}{0.909}\errstd{0.001} & 6.7m & 
             \cellcolor{lightred!20}{36.53}\errstd{0.04} & \cellcolor{lightred!20}{0.850}\errstd{0.000} & 8.6m \\

    \midrule
    \multicolumn{13}{c}{Synthetic dataset} \\ 
    \midrule

    FDK \cite{feldkamp1984conebeam}            & 13.47\errstd{0.05} & 0.050\errstd{0.001} & -- & 
                     16.01\errstd{0.02} & 0.077\errstd{0.001} & -- & 
                     17.67\errstd{0.03} & 0.095\errstd{0.001} & -- & 
                     22.86\errstd{0.04} & 0.272\errstd{0.002} & -- \\

    CGLS \cite{bjorck1996cgls}           & 23.70\errstd{0.04} & 0.517\errstd{0.006} & 0.8s & 
                     25.47\errstd{0.04} & 0.542\errstd{0.007} & 0.8s & 
                     26.48\errstd{0.01} & 0.558\errstd{0.002} & 0.8s & 
                     28.68\errstd{0.01} & 0.661\errstd{0.001} & 0.9s \\

    SART \cite{andersen1984sart}           & 25.23\errstd{0.06} & 0.671\errstd{0.003} & 6.2s & 
                     27.43\errstd{0.05} & 0.701\errstd{0.003} & 10.6s & 
                     28.75\errstd{0.03} & 0.711\errstd{0.001} & 16.0s & 
                     31.84\errstd{0.03} & 0.818\errstd{0.001} & 30.7s \\
    
    SART-TV \cite{jia2011sarttv}        & 26.19\errstd{0.08} & 0.739\errstd{0.002} & 32.0s & 
                     28.81\errstd{0.06} & 0.792\errstd{0.002} & 57.4s & 
                     30.39\errstd{0.04} & 0.817\errstd{0.001} & 1.5m & 
                     32.45\errstd{0.03} & 0.873\errstd{0.001} & 2.3m \\

    ASD-POCS \cite{sidky2008asdpocs}       & 26.36\errstd{0.09} & 0.753\errstd{0.002} & 44.1s & 
                     29.14\errstd{0.04} & 0.803\errstd{0.003} & 51.0s & 
                     30.82\errstd{0.04} & 0.826\errstd{0.001} & 52.7s & 
                     \cellcolor{lightyellow!20}{34.52}\errstd{0.06} & \cellcolor{lightyellow!20}{0.901}\errstd{0.002} & 1.7m \\
    
    NAF \cite{zha2022naf}            & \cellcolor{lightorange!20}{26.90}\errstd{0.11} & \cellcolor{lightyellow!20}{0.758}\errstd{0.002} & 1.1m & 
                     \cellcolor{lightorange!20}{29.69}\errstd{0.08} & \cellcolor{lightorange!20}{0.801}\errstd{0.003} & 2.2m & 
                     \cellcolor{lightyellow!20}{31.04}\errstd{0.03} & 0.819\errstd{0.000} & 3.4m & 
                     34.11\errstd{0.05} & 0.892\errstd{0.002} & 5.6m \\

    SAX-Nerf \cite{cai2024saxnerf}       & \cellcolor{lightyellow!20}{26.66}\errstd{0.11} & \cellcolor{lightorange!20}{0.764}\errstd{0.002} & 30.3m & 
                     \cellcolor{lightyellow!20}{29.47}\errstd{0.06} & \cellcolor{lightorange!20}{0.801}\errstd{0.002} & 36.6m & 
                     30.99\errstd{0.04} & 0.820\errstd{0.001} & 43.0m & 
                     \cellcolor{lightyellow!20}{34.57}\errstd{0.02} & 0.900\errstd{0.001} & 55.7m \\

    3DGR-CT \cite{li20253dgrct}       & 20.23\errstd{0.15} & 0.686\errstd{0.005} & 2.0h & 
                 24.20\errstd{0.12} & 0.746\errstd{0.005} & 2.0h & 
                 27.23\errstd{0.05} & 0.786\errstd{0.001} & 2.0h & 
                 32.25\errstd{0.01} & 0.879\errstd{0.000} & 2.0h \\

    R$^{2}$-Gaussian \cite{zha2024r2gaussian}    & 25.23\errstd{0.11} & 0.702\errstd{0.002} & 9.2m & 
                     28.61\errstd{0.11} & 0.781\errstd{0.003} & 8.0m & 
                     \cellcolor{lightorange!20}{31.11}\errstd{0.07} & \cellcolor{lightorange!20}{0.830}\errstd{0.001} & 7.2m & 
                     \cellcolor{lightred!20}{36.09}\errstd{0.01} & \cellcolor{lightorange!20}{0.925}\errstd{0.000} & 5.6m \\

    \textbf{Ours}  & \cellcolor{lightred!20}{27.45}\errstd{0.13} & \cellcolor{lightred!20}{0.813}\errstd{0.002} & 5.9m & 
                 \cellcolor{lightred!20}{31.06}\errstd{0.08} & \cellcolor{lightred!20}{0.875}\errstd{0.002} & 6.5m & 
                 \cellcolor{lightred!20}{32.88}\errstd{0.03} & \cellcolor{lightred!20}{0.898}\errstd{0.001} & 7.0m & 
                 \cellcolor{lightorange!20}{35.32}\errstd{0.01} & \cellcolor{lightred!20}{0.928}\errstd{0.000} & 7.7m \\
    
    \bottomrule
\end{tabular}
\end{center}
\end{table*}

\paragraph{Implementation details} We implement our method in PyTorch with CUDA on an NVIDIA H200 GPU. We construct the Gaussian field using a 20-layer strategy, where a new layer of 2500 Gaussians is introduced every 500 iterations, guided by the reconstructed 3D error maps. To ensure sampling is directed toward meaningful structural errors, the positive error map is denoised using a soft Otsu mask \cite{otsu1979threshold} and a 3D Gaussian blur with a standard deviation $\sigma = 2$ to yield an importance map. From this map, we sample locations for new Gaussians using the Gumbel-max trick \cite{gumbel1958statistics} with temperature $\tau = 0.005$. To progressively capture finer details, new Gaussians are initialized with a scale reduced to half of the current model's average and a density scaled by $\eta = 0.05$ (Eq.~\ref{eq:init_density_densification}). Concurrently, the negative error map guides our layered sparsification. We sample 30K fusion centers and aggregate nearby Gaussians within a radius of $\epsilon = 0.05$ into a single, less dense primitive with density scale $\zeta=1.0$ (Eq.~\ref{eq:init_density_sparsification}). This layer-building phase continues until all layers are placed, with all existing Gaussians being jointly optimized. Afterwards, vanilla density control~\cite{kerbl3Dgaussians} is enabled for a final fine-tuning stage. We set $\lambda_{\text{SSIM}} = 0.25$, following standard practice in 3DGS~\cite{kerbl3Dgaussians}, and $\lambda_{\text{TV}} = 0.25$, chosen via grid search. Across all experiments, these weights are fixed and the total optimization runs for 30K iterations. To assess reconstruction quality, we use the 3D PSNR and SSIM metrics, following the implementation provided in R$^2$-Gaussian~\cite{zha2024r2gaussian}.

\begin{figure*}[t]
    \centering
    \includegraphics[width=0.9\textwidth]{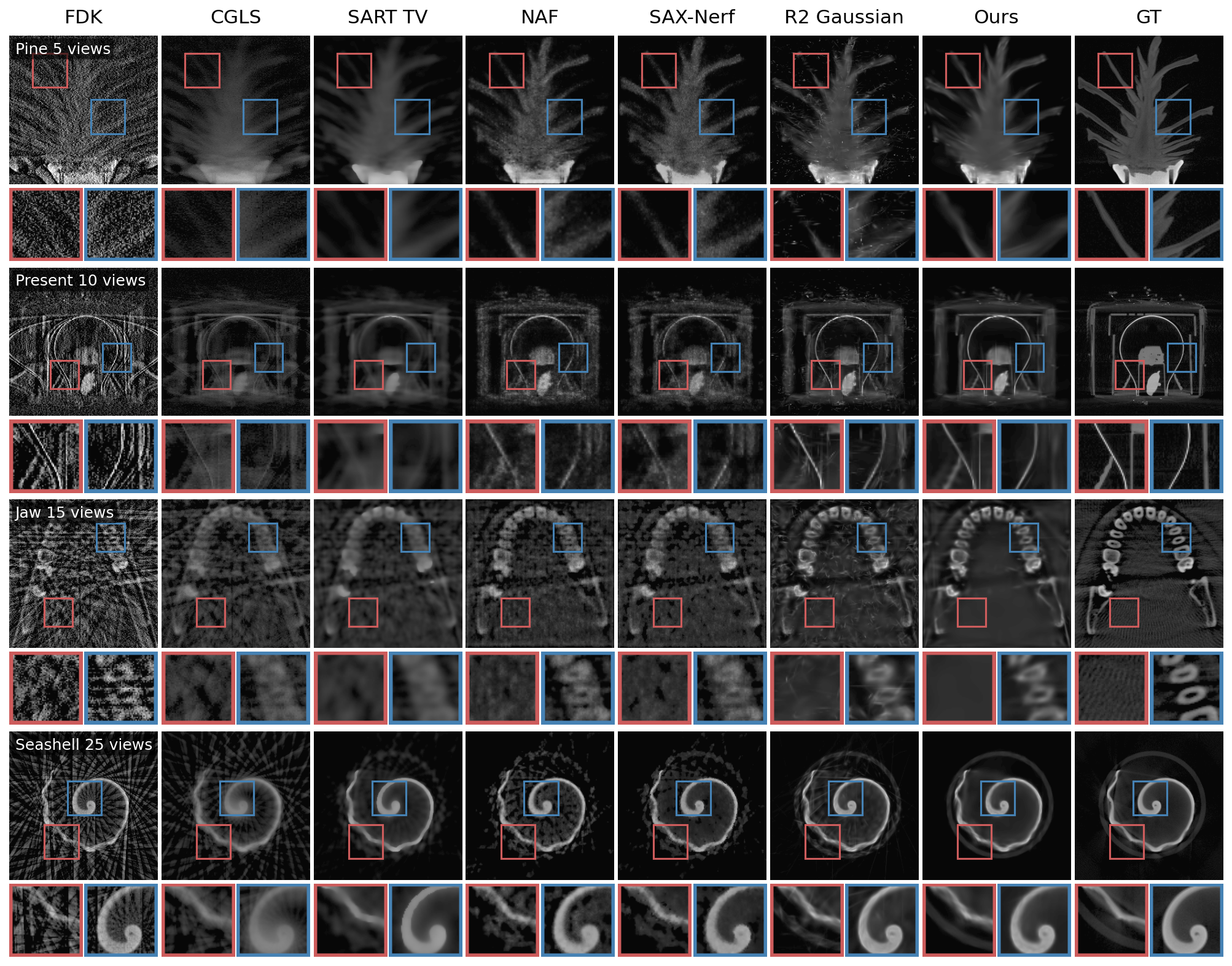}
    \caption{Qualitative evaluation of reconstruction algorithms under varying degrees of data sparsity. Our coarse-to-fine approach uses a 3D volumetric error map to strategically allocate model capacity, focusing refinement only on regions with high structural error. This targeted strategy avoids overfitting to sparse views, resulting in a cleaner and more geometrically accurate reconstruction. Zoomed-in patches are provided for a clearer inspection of reconstruction quality.}
    \label{fig:comparison_rec}
\end{figure*}

\paragraph{Baselines} We benchmark our method against traditional reconstruction techniques, as well as recent implicit and explicit models. This comparison is limited to single-scene reconstruction methods, as cross-scene approaches that require training on external datasets are not applicable to our setting. As classical baselines, we use the analytical FDK~\cite{feldkamp1984conebeam} algorithm and representative iterative methods: CGLS~\cite{bjorck1996cgls}, SART~\cite{andersen1984sart}, SART-TV~\cite{jia2011sarttv}, and ASD-POCS~\cite{sidky2008asdpocs}. All classical methods are implemented using the TIGRE toolbox~\cite{biguri2016tigre}. We enforced a non-negativity constraint and tuned the number of iterations for each classical iterative algorithm to achieve optimal results across all datasets. For implicit reconstruction, we use NAF~\cite{zha2022naf} and SAX-NeRF~\cite{cai2024saxnerf}, which model voxel-wise attenuation coefficients as continuous neural fields. For explicit reconstruction, we use 3DGR-CT~\cite{li20253dgrct}, which optimizes Gaussians through a differentiable CT projector, and R$^2$-Gaussian~\cite{zha2024r2gaussian}, which renders projections with a radiative rasterizer.

\subsection{Baseline comparison}

The performance of our layer-based method is evaluated both quantitatively and qualitatively. \cref{tab:comparison_rec} reports 3D PSNR and SSIM metrics for various sparse-view configurations, where our method demonstrates improved performance. A paired Wilcoxon signed-rank test (supp.\ Sec.~E) confirms that these gains are statistically significant, except R$^2$-Gaussian at 25 views. These results are visually supported in \cref{fig:comparison_rec}, where our layer-based model produces cleaner transitions between neighboring views with fewer artifacts. More detailed per-scene comparison is provided in the supplementary material (Sec.~C).

\paragraph{Analysis of reconstruction accuracy}

Our method demonstrates its main strengths in sparse-view settings (\eg 5--15 views). This advantage stems from our coarse-to-fine strategy, which ensures better geometric fidelity under limited angular coverage. Conversely, in data-rich settings (\eg 25 synthetic views, where our method falls behind R$^2$-Gaussian), projections provide more reliable signals from all directions, which is sufficient to optimize all Gaussians at once. As a trade-off of this design, some parts of the reconstructions may look blurred, without impairing our quantitative gains in sparse-view settings.

\paragraph{Analysis of runtime}

Our method's runtime is comparable to R$^2$-Gaussian~\cite{zha2024r2gaussian}. Periodic layered densification and sparsification add extra computation. However, this cost is marginal and is balanced by the efficiency gains of the layered strategy. Instead of optimizing all $N$ Gaussians from the start, our method incrementally builds the scene in $L$ stages, operating on a smaller subset of primitives for a significant portion of the training. Overall, our layered approach yields a more compact model with fewer Gaussians than a single-layer initialization (\cref{tab:ablation_depth,tab:ablation_sparsification}). Still, similar to other per-scene methods, our approach requires minutes per scan, compared to seconds for classical solvers (supp.\ Sec.~F).

\subsection{Ablation study}

\paragraph{Source of the sparse-view gain} Tab.~\ref{tab:ablation_chain} shows that the guidance-free variant (2nd column) already outperforms R$^2$-Gaussian at low view counts, \ie most of the sparse-view gain comes from the coarse-to-fine layered schedule. Error-guided placement contributes a smaller but growing increment. The remaining gap to the full model comes from vanilla density control (VDC) and layered sparsification.
\begin{table}[ht]
\caption{Ablation chain isolating each mechanism's contribution (3D PSNR), pooling all 23 scenes. Cell color shows the change relative to the previous column (green = gain, red = loss).}
\label{tab:ablation_chain}
\centering
\scriptsize
\setlength{\tabcolsep}{4pt}
\begin{tabular}{@{}c c ccccc@{}}
\toprule
Views & \makecell{R$^{2}$-Gaussian \\ (baseline)} &
\makecell{layered \\ (random)} &
\makecell{$+$guidance} &
$+$VDC &
\makecell{$+$spars. \\ (full model)} \\
\midrule
5  & 25.49 & \cellcolor{green!22}27.34 & \cellcolor{green!4}27.43  & \cellcolor{red!4}27.32   & \cellcolor{green!8}27.47 \\
10 & 29.04 & \cellcolor{green!22}30.68 & \cellcolor{green!8}30.84  & \cellcolor{red!4}30.82   & \cellcolor{green!8}31.26 \\
15 & 31.55 & \cellcolor{green!15}32.35 & \cellcolor{green!8}32.62  & \cellcolor{green!4}32.73 & \cellcolor{green!8}33.19 \\
25 & 36.01 & \cellcolor{red!22}34.00   & \cellcolor{green!15}34.77 & \cellcolor{green!15}35.53 & \cellcolor{red!4}35.45  \\
\bottomrule
\end{tabular}
\end{table}

\paragraph{Layered densification} We investigate how reconstruction quality is affected by the number of layers. Specifically, we introduce a total of 50K primitives divided equally into $L$ layers, testing for different values of $L$. \cref{tab:ablation_depth} shows that multi-layer configurations outperform the single-layer baseline ($L = 1$), with the former achieving their performance with fewer primitives and less training time. Across all views, the 20-layer configuration scores the best results.

\begin{table}[ht]
\centering
\caption{Ablation on the number of layers ($L$) in the 10-view setting. Multi-layer architecture outperforms the single-layer baseline while using fewer primitives ($N$) and less training time. $L=20$ results in the best trade-off.}
\label{tab:ablation_depth}
\footnotesize
\setlength{\tabcolsep}{2pt}
\begin{tabular}{@{}ccccccccc@{}}
\toprule
& \multicolumn{4}{c}{Real Dataset} & \multicolumn{4}{c}{Synthetic Dataset} \\
\cmidrule(lr){2-5} \cmidrule(lr){6-9}
$L$ & PSNR$\uparrow$ & SSIM$\uparrow$ & $N$$\downarrow$ & Time$\downarrow$
    & PSNR$\uparrow$ & SSIM$\uparrow$ & $N$$\downarrow$ & Time$\downarrow$ \\
\midrule
1  & 32.37 & 0.857 & 50K & 7.2m & 30.26 & 0.852 & 54K & 7.5m \\
5  & 32.95 & 0.878 & 25K & 6.3m & 30.37 & 0.856 & 39K & 7.0m \\
10 & 33.03 & 0.883 & 21K & 6.0m & 30.39 & 0.856 & 34K & 6.7m \\
\cellcolor{gray!20}20 & \cellcolor{gray!20}33.13 & \cellcolor{gray!20}0.887 & \cellcolor{gray!20}19K & \cellcolor{gray!20}5.8m &
\cellcolor{gray!20}30.47 & \cellcolor{gray!20}0.857 & \cellcolor{gray!20}31K & \cellcolor{gray!20}6.4m \\
30 & 32.92 & 0.881 & 17K & 5.8m & 30.45 & 0.857 & 29K & 6.3m \\
\bottomrule
\end{tabular}
\end{table}

\paragraph{Layered sparsification} We evaluate the fusion radius $r$ and the number of sampled centers $k$, which control the degree of structural regularization. Unlike standard density-based pruning, our approach uses 3D error maps to target over-represented regions. As shown in~\cref{tab:ablation_sparsification}, performance depends on a balance between insufficient fusion and overly aggressive merging (over-smoothing). Note that while we sample $k$ centers, the actual fusions are significantly fewer due to neighborhood overlaps during the process.

\paragraph{3D error map guidance} Since under sparse view settings the reconstruction of the 3D error map can exhibit artifacts, we analyze the reliability of our guidance signal across several design choices.

\textit{Masking.} We analyze the impact of the soft Otsu mask during error-guided
densification, finding that it provides a spatial prior for reconstruction quality and model compactness (supp. Sec. D). Without it, the model tends to place Gaussians in empty space to minimize 2D projection errors, a form of overfitting that degrades the 3D structure. By constraining densification to the object's volume, the mask ensures model capacity is used to refine true geometric details.

\begin{figure}[ht]
  \centering
  \includegraphics[width=1.0\linewidth]{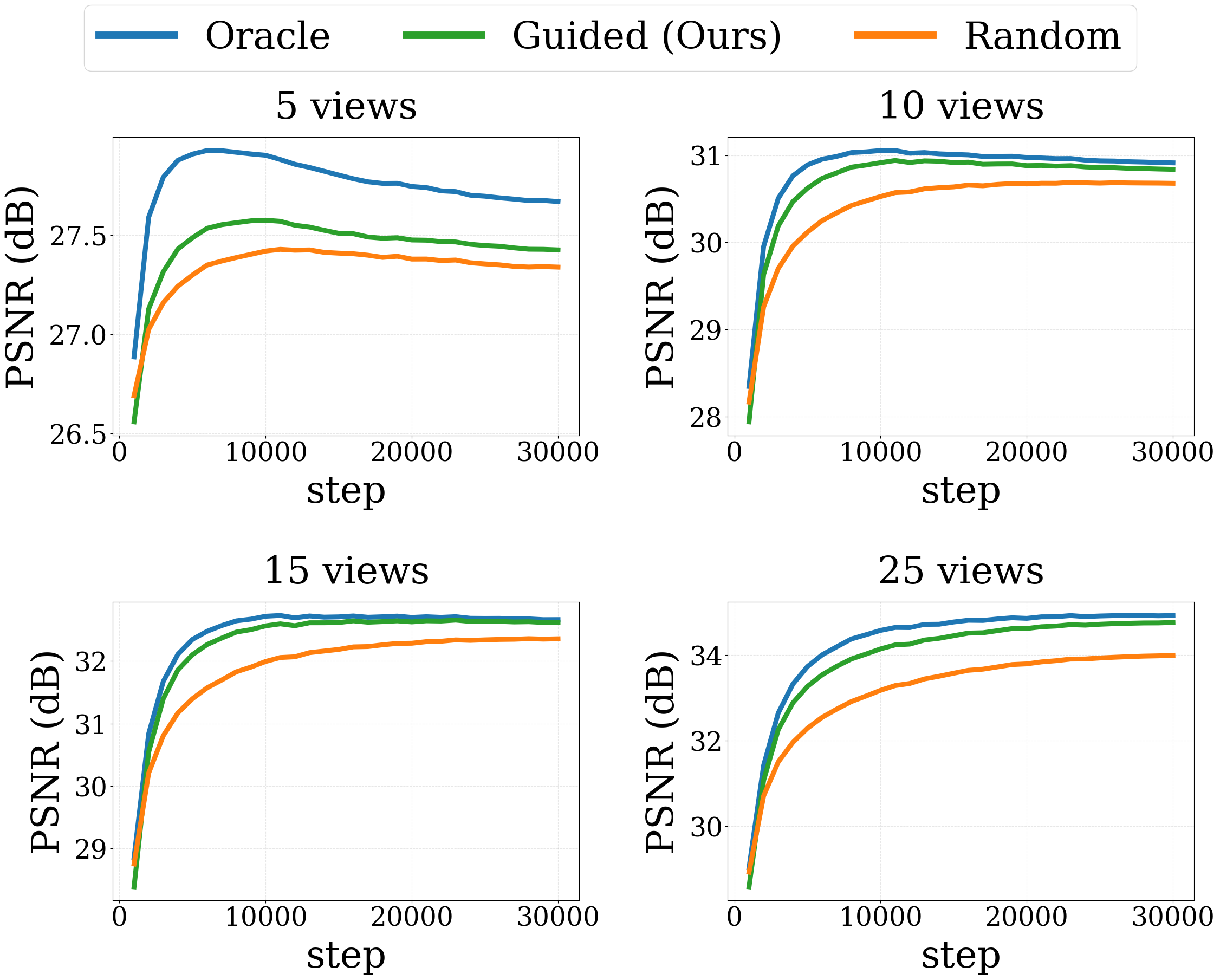}
   \caption{Comparison of guidance strategies: Random vs. Ours (Reconstructed Error) vs. Oracle (Ground Truth Error).}
   \label{fig:ablation_guided_vs_uniform_wacv}
\end{figure}

\textit{Sampling.} We compare our error-guided placement against uniform sampling and an oracle (i.e., ideal) upper bound, obtained as the difference between the ground truth volume and the voxelized state of the current model. To isolate the structural benefit of the 3D guidance, all other density control mechanisms are disabled. The results in \cref{fig:ablation_guided_vs_uniform_wacv} demonstrate that our residual-driven guidance outperforms uniform sampling, especially during the layer-building phase (first 10K iterations). This complements \cref{tab:ablation_chain}, where guidance provides a smaller, consistent improvement on top of the layered schedule.

\textit{Tomographic solver.} We further evaluate CGLS against unconstrained SART and SART-TV for reconstructing the 3D error map, and find comparable final reconstruction accuracy across all three (supp. Sec. D). This is due to the error map serving only as a guidance signal for layer initialization rather than a direct reconstruction output, with the denoising step suppressing potential back-projection noise. Since CGLS requires less computational time, we adopt it as the default solver.

\begin{table}[ht]
\centering
\caption{Ablation on sparsification hyperparameters, the fusion radius ($r$) and the number of sampled fusion centers ($k$) in the 10-view setting. $r=0.05$, $k=30$K give the best trade-off between compactness and fidelity.}
\label{tab:ablation_sparsification}
\footnotesize
\setlength{\tabcolsep}{2pt}
\begin{tabular}{@{}cccccccccc@{}}
\toprule
& & \multicolumn{4}{c}{Real Dataset} & \multicolumn{4}{c}{Synthetic Dataset} \\
\cmidrule(lr){3-6} \cmidrule(lr){7-10}
$r$ & $k$ & PSNR$\uparrow$ & SSIM$\uparrow$ & $N$$\downarrow$ & Time$\downarrow$
         & PSNR$\uparrow$ & SSIM$\uparrow$ & $N$$\downarrow$ & Time$\downarrow$ \\
\midrule
0.01 & 1K  & 33.13 & 0.887 & 19K & 6.0m & 30.44 & 0.857 & 32K & 6.6m \\
0.05 & 10K & 33.50 & 0.890 & 10K & 6.1m & 30.74 & 0.866 & 16K & 6.5m \\
\cellcolor{gray!20}0.05 & \cellcolor{gray!20}30K & \cellcolor{gray!20}33.58 & \cellcolor{gray!20}0.892 & \cellcolor{gray!20}8K & \cellcolor{gray!20}6.4m &
\cellcolor{gray!20}30.91 & \cellcolor{gray!20}0.872 & \cellcolor{gray!20}11K & \cellcolor{gray!20}6.7m \\
0.10 & 10K & 33.54 & 0.890 & 7K  & 6.1m & 30.82 & 0.871 & 11K & 6.4m \\
0.10 & 30K & 33.51 & 0.886 & 7K  & 6.1m & 30.90 & 0.873 & 9K  & 6.8m \\
\bottomrule
\end{tabular}
\end{table}
\section{Conclusion}

In this work, we presented a geometry-aware additive reconstruction approach for sparse-view CT using error-guided residual fitting. Our strategy represents the volume by introducing successive layers of Gaussian primitives with progressively smaller scales and densities, thereby imposing a coarse-to-fine structural prior. This progressive initialization is directed by a reconstructed 3D error field that enables model capacity allocation by directly targeting volumetric inaccuracies. The methodology mitigates the overfitting issues inherent in existing Gaussian-based methods, which often struggle with sparse projection data when initialized with a dense set of primitives. 

\paragraph{Limitations}

Similar to other per-scene optimization methods, our approach requires minutes per scan, compared to seconds for classical solvers, making it best suited to settings where reconstruction quality at low dose matters more than speed. Additionally, our real-data experiments (5, 10, 15 views) use projections re-simulated from real volumes.

\section*{Acknowledgments}
Funded by the European Union -- Next Generation EU, Mission 4 Component 1, CUP I52B24000520005, and by the project XCT-Lab, CUP I53C25001540003 co-financed by the European Union within the European Regional Development Fund (ERDF) Programme 2021--2027.

{
    \small
    \bibliographystyle{ieeenat_fullname}
    \bibliography{main}
}

\clearpage
\appendix

\section{Model initialization}
\label{section:init}

\subsection{First layer initialization}
For consistent sampling across layers, the initialization of the first layer of Gaussians, $G^{(0)}$, employs an importance sampling strategy based on the Gumbel-Max trick. Unlike subsequent layers, which are guided by 3D error maps, the first layer is guided by the initial volumetric reconstruction, \eg CGLS. This initial volume serves as a coarse density map, where voxel intensities represent the probability of belonging to the object.

\subsection{Otsu soft masking}
\label{paragraph:soft_mask}

While various solvers can provide the initial density for Gaussian placement, we employ SART-TV \cite{biguri2016tigre} to compute the object mask. We select SART-TV for this role because of its superior ability to produce volumes with well-defined edges and reduced artifacts, which are essential for creating a reliable spatial prior. Although more computationally expensive than CGLS or SART, this reconstruction is performed only once at the beginning of the pipeline.

To account for reconstruction uncertainty and detail loss associated with hard thresholding under sparse-view conditions, we replace the binary mask with a probabilistic \emph{soft} mask. First, for each voxel $\mathbf{x}$, we calculate a normalized and scaled distance $d(\mathbf{x})$ from the Otsu threshold $t^*$:
\begin{equation} \label{eq:scaled_diff}
d(\mathbf{x}) = \beta \frac{\mathbf{V_{\text{init}}}(\mathbf{x}) - t^{\ast}}{\sigma_V},
\end{equation}
where $\beta > 0$ is a steepness parameter and $\sigma_V$ is the standard deviation of the volume's intensities. This step quantifies how far each voxel is from the decision boundary. Second, we apply the logistic sigmoid function to map this distance into a probabilistic value:
\begin{equation} \label{eq:soft_mask_final}
    \mathbf{M}(\mathbf{x}) = \frac{1}{1 + \exp(-d(\mathbf{x}))}.
\end{equation}
This yields a smooth mask with values in $[0, 1]$, representing the probability of a voxel belonging to the object.

\section{Sampling procedure}
\label{section:sampling}

To guide the placement of new Gaussians (densification) and the fusion of existing ones (sparsification), we sample locations from the 3D error map, $\Err^{(\layer)}$. Our procedure begins by decomposing this map into its positive and negative components, $\Err_{\text{pos}}^{(\layer)}$ and $\Err_{\text{neg}}^{(\layer)}$, which are sampled independently. The positive map, which guides densification, undergoes a denoising step prior to sampling to ensure new primitives are placed in regions of coherent error rather than noise. The negative map is sampled directly to identify candidates for fusion. For both maps, we employ an error-guided importance sampling strategy.

\subsection{Error-guided Gumbel sampling}

To sample positions from either the positive or negative error maps, we use the Gumbel-Max trick~\cite{gumbel1958statistics}. This technique allows for efficient importance sampling from a discrete distribution defined by unnormalized scores. This is particularly beneficial in large 3D volumes where computing a partition function would be computationally expensive.

Let $\eerr^{(\layer)} = \Err^{(l)}(\vx_\gausidx)$ denote the absolute error value at position $\vx_\gausidx$, and let $\tau$ be a temperature parameter controlling the stochasticity of the process. We generate Gumbel noise $g_\gausidx$ from the standard Gumbel distribution:
$$
g_\gausidx = -\log(-\log(u_\gausidx)),
$$
where $u_\gausidx \sim \text{Uniform}(0, 1)$. The final score for position $\vx_\gausidx$ is computed as:
$$
s_\gausidx^{(\layer)} = |\eerr^{(\layer)}| / \tau + g_\gausidx.
$$
We then select the top-$k$ highest-scoring indices $\gausidx_1, \ldots, \gausidx_k$ to form the set of sampled locations for layer $l$.

\begin{figure*}[t]
    \centering
    \includegraphics[width=0.9\textwidth]{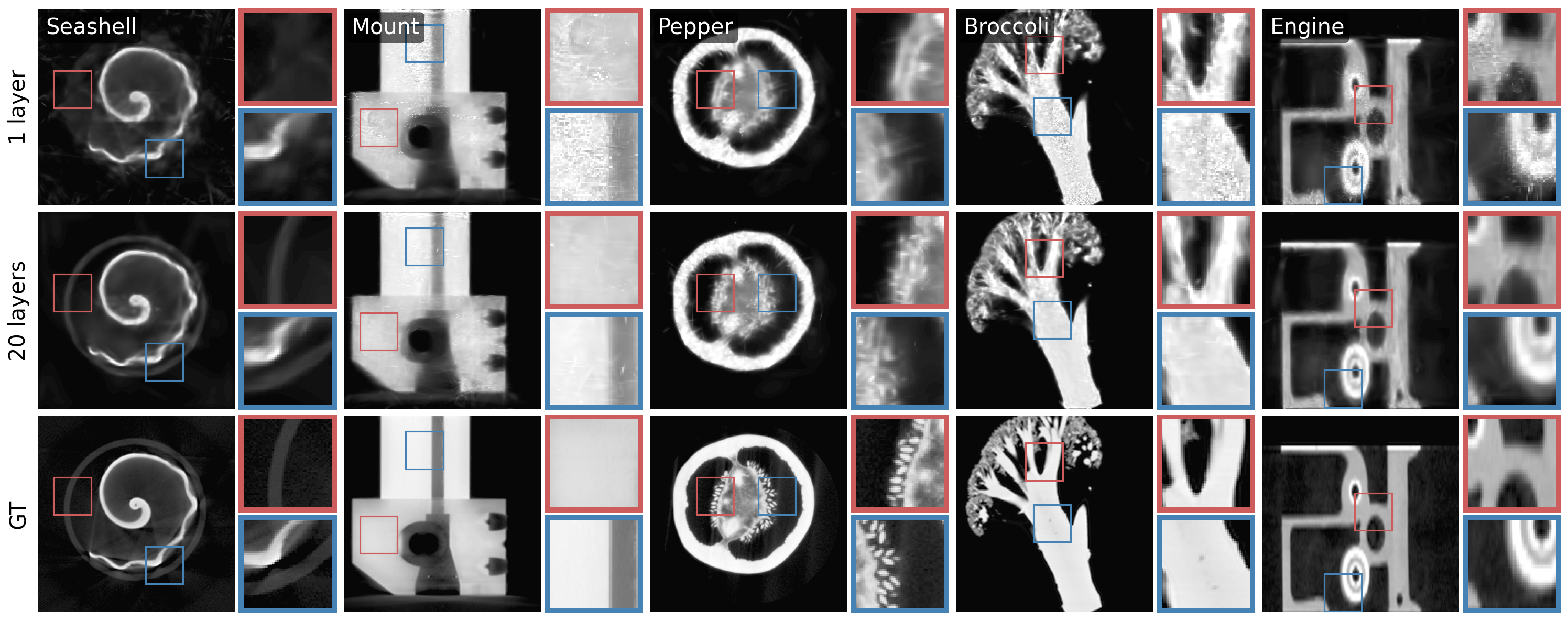}
    \caption{Comparison between 1- \& 20-layer models.}
    \label{fig:ablation_depth}
\end{figure*}

\subsection{Denoising of the error map}
\label{section:denoise}

The error volume reconstructed from sparse-view data, $\Err^{(\layer)}$, often contains artifacts such as streaks and noise. To ensure that new Gaussians are placed in regions of meaningful error rather than artifacts, we apply a two-stage denoising process to the positive component, $\Err_{\text{pos}}^{(\layer)}$, before sampling. First, we apply a probabilistic soft mask, $\mask(\vx)$, via a Hadamard product: $\smErr_{\text{pos}}^{(\layer)} = \mask \odot \Err_{\text{pos}}^{(\layer)}$ to truncate geometric artifacts and background noise. Second, the masked volume is smoothed with a Gaussian blur to suppresses high-frequency noise.

\label{section:per_scene_comparison}
\begin{table*}[!t]
\centering
\caption{3D PSNR comparison between R2-Gaussian and our method across different numbers of sparse views on synthetic and real datasets. Gray-colored numbers indicate R2-Gaussian metrics obtained with a set of parameters optimized for the sparse-view setting.}
\label{tab:per_scene_comparison}
\footnotesize
\setlength{\tabcolsep}{7pt}
\begin{tabular}{l 
                c c   
                c c   
                c c   
                c c}  
\toprule
\multirow{3}{*}{Scene} & \multicolumn{2}{c}{{5 views}} & \multicolumn{2}{c}{{10 views}} & \multicolumn{2}{c}{{15 views}} & \multicolumn{2}{c}{{25 views}} \\
\cmidrule(lr){2-3} \cmidrule(lr){4-5} \cmidrule(lr){6-7} \cmidrule(lr){8-9}
& R2-Gaussian & Ours & R2-Gaussian & Ours & R2-Gaussian & Ours & R2-Gaussian & Ours \\

\midrule
\multicolumn{9}{c}{Real dataset} \\ 
\midrule

Pine       & \splitscore{29.93}{31.49} & 32.04 & \splitscore{33.94}{35.26} & 35.88 & \splitscore{36.52}{37.03} & 37.68 & \splitscore{38.10}{37.70} & 37.84 \\
Seashell   & \splitscore{29.00}{29.04} & 30.97 & \splitscore{34.99}{34.73} & 37.43 & \splitscore{37.81}{36.57} & 39.24 & \splitscore{39.53}{38.77} & 41.52 \\
Walnut     & \splitscore{22.79}{23.15} & 23.24 & \splitscore{26.76}{26.97} & 27.47 & \splitscore{28.87}{28.74} & 29.47 & \splitscore{28.94}{29.91} & 30.01 \\
\rowcolor{gray!20}
\textbf{Average} & \splitscore{27.24}{27.89} & \textbf{28.75} & \splitscore{31.90}{32.32} & \textbf{33.59} & \splitscore{34.40}{34.11} & \textbf{35.47} & \splitscore{35.52}{35.46} & \textbf{36.46} \\

\midrule
\multicolumn{9}{c}{Synthetic dataset} \\ 
\midrule

Chest      & \splitscore{19.39}{22.43} & 22.88 & \splitscore{22.58}{26.38} & 26.44 & \splitscore{26.53}{28.07} & 28.44 & \splitscore{32.18}{30.50} & 31.48 \\
Foot       & \splitscore{22.63}{24.54} & 24.58 & \splitscore{25.91}{27.15} & 27.60 & \splitscore{27.78}{28.86} & 29.18 & \splitscore{30.38}{30.26} & 30.53 \\
Head       & \splitscore{24.04}{26.49} & 26.97 & \splitscore{28.79}{30.77} & 31.14 & \splitscore{30.77}{32.10} & 32.55 & \splitscore{36.86}{35.68} & 36.34 \\
Jaw        & \splitscore{24.45}{24.57} & 25.06 & \splitscore{27.20}{27.48} & 28.83 & \splitscore{29.31}{29.49} & 30.94 & \splitscore{33.35}{32.60} & 33.47 \\
Pancreas   & \splitscore{22.01}{25.16} & 25.40 & \splitscore{25.61}{27.15} & 27.49 & \splitscore{28.43}{29.07} & 29.38 & \splitscore{33.08}{31.01} & 32.39 \\
Beetle     & \splitscore{32.52}{32.88} & 32.94 & \splitscore{34.98}{34.22} & 34.65 & \splitscore{37.39}{35.45} & 36.41 & \splitscore{40.09}{36.12} & 37.36 \\
Bonsai     & \splitscore{21.68}{24.92} & 25.10 & \splitscore{23.78}{28.33} & 28.50 & \splitscore{26.18}{29.88} & 30.00 & \splitscore{33.06}{32.03} & 32.56 \\
Broccoli   & \splitscore{18.37}{19.80} & 19.95 & \splitscore{20.95}{22.48} & 22.54 & \splitscore{23.13}{24.96} & 25.01 & \splitscore{29.25}{28.16} & 28.62 \\
Kingsnake  & \splitscore{31.80}{33.58} & 34.02 & \splitscore{35.33}{36.22} & 36.73 & \splitscore{36.19}{36.47} & 36.84 & \splitscore{39.03}{37.22} & 37.89 \\
Pepper     & \splitscore{16.25}{17.97} & 18.42 & \splitscore{20.16}{26.24} & 26.43 & \splitscore{24.21}{28.76} & 29.16 & \splitscore{35.08}{32.52} & 34.21 \\
Backpack   & \splitscore{26.60}{27.75} & 28.15 & \splitscore{29.13}{29.30} & 29.96 & \splitscore{31.07}{30.19} & 31.07 & \splitscore{34.97}{31.17} & 32.70 \\
Engine     & \splitscore{17.65}{20.27} & 20.42 & \splitscore{22.27}{24.71} & 25.27 & \splitscore{27.10}{29.27} & 30.24 & \splitscore{35.23}{33.45} & 35.08 \\
Mount      & \splitscore{19.99}{24.73} & 24.37 & \splitscore{21.58}{30.50} & 30.46 & \splitscore{25.00}{32.47} & 33.32 & \splitscore{37.39}{35.58} & 36.92 \\
Present    & \splitscore{26.10}{26.27} & 26.88 & \splitscore{28.73}{28.24} & 29.35 & \splitscore{30.26}{29.14} & 30.37 & \splitscore{35.04}{31.18} & 33.42 \\
Teapot     & \splitscore{28.77}{29.33} & 29.98 & \splitscore{37.91}{38.58} & 39.43 & \splitscore{40.70}{41.10} & 41.31 & \splitscore{45.81}{43.47} & 43.51 \\
\rowcolor{gray!20}
\textbf{Average} & \splitscore{23.48}{25.38} & \textbf{25.67} & \splitscore{27.00}{29.18} & \textbf{29.65} & \splitscore{29.60}{31.02} & \textbf{31.62} & \splitscore{\textbf{35.39}}{33.40} & 34.43 \\

\bottomrule
\end{tabular}
\end{table*}

\section{Per-scene comparison}
We compare our layer-based approach with the R$^2$-Gaussian model in Table \ref{tab:per_scene_comparison}. To ensure a fair comparison on the sparse-view datasets, we address overfitting issue in standard R$^2$-Gaussian model \cite{zha2024r2gaussian}. R$^2$-Gaussian model trained with its original parameters tends to overfit to sparse views, resulting in severe needle-like artifacts, especially in settings with very few input images. To mitigate this effect and establish a stronger baseline, we adjusted parameters in favor to the sparse-view setting. Specifically, we (1) increased Total Variation regularization with a weight of $\lambda_{\text{TV}} = 0.25$ to encourage smoother geometry; (2) increasing the minimum allowed Gaussian scale to $0.005$ to prevent overly thin structures; and (3) increased the densification gradient threshold to $0.001$ to reduce excessive splitting and cloning. Collectively, these changes regularize the model and improve robustness under sparse-view conditions. However, they introduce a trade-off: a less-regularized model achieves higher fidelity in higher-view settings (e.g., 25 views), while the more-regularized model tends to oversmooth results and lowers the metrics. Despite this, our layer-based strategy achieves better results.

\section{Ablations}

\subsection{Layered densification}
\begin{table}[ht]
\centering
\caption{Ablation on the number of layers ($L$) across different sparse-view settings. Multi-layer architecture outperforms the single-layer baseline while using fewer primitives ($N$) and less training time. $L=20$ results in the best trade-off.}
\label{tab:ablation_depth_supplementary}
\footnotesize
\setlength{\tabcolsep}{2pt}
\begin{tabular}{@{}clcccccccc@{}}
\toprule
& & \multicolumn{4}{c}{Real Dataset} & \multicolumn{4}{c}{Synthetic Dataset} \\
\cmidrule(lr){3-6} \cmidrule(lr){7-10}
Views & $L$ & PSNR$\uparrow$ & SSIM$\uparrow$ & $N$$\downarrow$ & Time$\downarrow$
           & PSNR$\uparrow$ & SSIM$\uparrow$ & $N$$\downarrow$ & Time$\downarrow$ \\
\midrule

\multirow{5}{*}{\rotatebox{0}{5}}
& 1  & 27.98 & 0.777 & 50K & 6.7m & 26.91 & 0.781 & 73K & 7.4m \\
& 5  & 28.49 & 0.800 & 21K & 5.9m & 27.07 & 0.789 & 44K & 7.1m \\
& 10 & 28.18 & 0.807 & 18K & 5.7m & 27.11 & 0.792 & 32K & 6.8m \\
& \cellcolor{gray!20}20 & \cellcolor{gray!20}28.50 & \cellcolor{gray!20}0.815 & \cellcolor{gray!20}16K & \cellcolor{gray!20}5.4m &
  \cellcolor{gray!20}27.14 & \cellcolor{gray!20}0.796 & \cellcolor{gray!20}27K & \cellcolor{gray!20}6.4m \\
& 30 & 28.50 & 0.814 & 15K & 5.3m & 27.17 & 0.799 & 25K & 6.1m \\
\cmidrule(lr){1-10}

\multirow{5}{*}{\rotatebox{0}{10}}
& 1  & 32.37 & 0.857 & 50K & 7.2m & 30.26 & 0.852 & 54K & 7.6m \\
& 5  & 32.95 & 0.878 & 25K & 6.3m & 30.37 & 0.856 & 39K & 7.0m \\
& 10 & 33.03 & 0.883 & 21K & 6.0m & 30.39 & 0.856 & 34K & 6.7m \\
& \cellcolor{gray!20}20 & \cellcolor{gray!20}33.13 & \cellcolor{gray!20}0.887 & \cellcolor{gray!20}19K & \cellcolor{gray!20}5.8m &
  \cellcolor{gray!20}30.47 & \cellcolor{gray!20}0.857 & \cellcolor{gray!20}31K & \cellcolor{gray!20}6.4m \\
& 30 & 32.93 & 0.881 & 17K & 5.0m & 30.45 & 0.857 & 29K & 6.3m \\
\cmidrule(lr){1-10}

\multirow{5}{*}{\rotatebox{0}{15}}
& 1  & 34.33 & 0.890 & 50K & 7.1m & 32.31 & 0.884 & 53K & 7.7m \\
& 5  & 34.87 & 0.903 & 29K & 6.7m & 32.33 & 0.887 & 41K & 7.3m \\
& 10 & 34.96 & 0.905 & 25K & 6.6m & 32.30 & 0.885 & 37K & 7.0m \\
& \cellcolor{gray!20}20 & \cellcolor{gray!20}35.05 & \cellcolor{gray!20}0.906 & \cellcolor{gray!20}22K & \cellcolor{gray!20}6.3m &
  \cellcolor{gray!20}32.38 & \cellcolor{gray!20}0.886 & \cellcolor{gray!20}35K & \cellcolor{gray!20}6.7m \\
& 30 & 34.60 & 0.896 & 20K & 6.3m & 32.33 & 0.884 & 32K & 6.6m \\
\cmidrule(lr){1-10}

\multirow{5}{*}{\rotatebox{0}{25}}
& 1  & 36.21 & 0.857 & 55K & 10.2m & 35.34 & 0.927 & 53K & 8.2m \\
& 5  & 36.62 & 0.855 & 46K & 9.9m  & 35.44 & 0.929 & 41K & 7.9m \\
& 10 & 36.65 & 0.854 & 41K & 9.3m  & 35.43 & 0.929 & 36K & 7.7m \\
& \cellcolor{gray!20}20 & \cellcolor{gray!20}36.42 & \cellcolor{gray!20}0.852 & \cellcolor{gray!20}40K & \cellcolor{gray!20}9.0m &
  \cellcolor{gray!20}35.40 & \cellcolor{gray!20}0.928 & \cellcolor{gray!20}33K & \cellcolor{gray!20}7.6m \\
& 30 & 34.27 & 0.812 & 25K & 8.3m  & 35.00 & 0.922 & 27K & 7.4m \\

\bottomrule
\end{tabular}
\end{table}
The effect of the number of layers is investigated in \cref{tab:ablation_depth_supplementary} across different sparse-view settings. We report 3D PSNR, 3D SSIM, the number of Gaussians, and training time. We find that multi-layer architectures generally outperform the single-layer baseline while using fewer primitives and less training time. A configuration with $20$ layers results in the best trade-off across all view settings. \cref{fig:ablation_depth} provides a visual comparison of multi-layer and one-layer approaches. 
 
\subsection{Layered sparsification}
\begin{table}[ht]
\centering
\caption{Ablation study on sparsification hyperparameters across different sparse-view settings. We vary the fusion radius ($r$) and the number of sampled fusion centers ($k$). A fusion radius of $r=0.05$ and the number of sampled fusion centers $k=30$K provide the best trade-off between model compactness and fidelity.}
\label{tab:ablation_sparsification_supplementary}
\footnotesize
\setlength{\tabcolsep}{1pt}
\begin{tabular}{@{}cclccccccccc@{}}
\toprule
& & & \multicolumn{4}{c}{Real Dataset} & \multicolumn{4}{c}{Synthetic Dataset} \\
\cmidrule(lr){4-7} \cmidrule(lr){8-11}
Views & $r$ & $k$ & PSNR$\uparrow$ & SSIM$\uparrow$ & $N$$\downarrow$ & Time$\downarrow$
              & PSNR$\uparrow$ & SSIM$\uparrow$ & $N$$\downarrow$ & Time$\downarrow$ \\
\midrule

\multirow{5}{*}{\rotatebox{0}{5}}
& 0.01 & 1K  & 28.50 & 0.815 & 16K & 5.4m & 27.17 & 0.796 & 28K & 6.5m \\
& 0.05 & 10K & 28.75 & 0.824 & 10K & 5.3m & 27.23 & 0.805 & 16K & 6.0m \\
& \cellcolor{gray!20}0.05 & \cellcolor{gray!20}30K & \cellcolor{gray!20}28.63 & \cellcolor{gray!20}0.828 & \cellcolor{gray!20}6K & \cellcolor{gray!20}5.7m &
  \cellcolor{gray!20}27.30 & \cellcolor{gray!20}0.812 & \cellcolor{gray!20}10K & \cellcolor{gray!20}5.9m \\
& 0.10 & 10K & 28.59 & 0.826 & 6K  & 5.2m & 27.27 & 0.811 & 10K & 5.6m \\
& 0.10 & 30K & 28.60 & 0.808 & 5K  & 5.2m & 27.31 & 0.814 & 7K  & 6.1m \\
\cmidrule(lr){1-11}

\multirow{5}{*}{\rotatebox{0}{10}}
& 0.01 & 1K  & 33.13 & 0.887 & 19K & 6.0m & 30.44 & 0.857 & 32K & 6.6m \\
& 0.05 & 10K & 33.50 & 0.890 & 10K & 6.1m & 30.74 & 0.866 & 16K & 6.5m \\
& \cellcolor{gray!20}0.05 & \cellcolor{gray!20}30K & \cellcolor{gray!20}33.58 & \cellcolor{gray!20}0.892 & \cellcolor{gray!20}8K & \cellcolor{gray!20}6.4m &
  \cellcolor{gray!20}30.91 & \cellcolor{gray!20}0.872 & \cellcolor{gray!20}11K & \cellcolor{gray!20}6.7m \\
& 0.10 & 10K & 33.54 & 0.890 & 7K  & 6.1m & 30.82 & 0.871 & 11K & 6.4m \\
& 0.10 & 30K & 33.51 & 0.886 & 7K  & 6.1m & 30.90 & 0.873 & 9K  & 6.8m \\
\cmidrule(lr){1-11}

\multirow{5}{*}{\rotatebox{0}{15}}
& 0.01 & 1K  & 35.04 & 0.906 & 22K & 6.5m & 32.32 & 0.885 & 36K & 6.9m \\
& 0.05 & 10K & 35.27 & 0.907 & 13K & 6.6m & 32.73 & 0.894 & 17K & 6.8m \\
& \cellcolor{gray!20}0.05 & \cellcolor{gray!20}30K & \cellcolor{gray!20}35.47 & \cellcolor{gray!20}0.908 & \cellcolor{gray!20}9K & \cellcolor{gray!20}7.0m &
  \cellcolor{gray!20}32.85 & \cellcolor{gray!20}0.897 & \cellcolor{gray!20}11K & \cellcolor{gray!20}7.0m \\
& 0.10 & 10K & 35.36 & 0.907 & 9K  & 6.5m & 32.80 & 0.896 & 11K & 6.9m \\
& 0.10 & 30K & 35.37 & 0.904 & 8K  & 6.7m & 32.83 & 0.897 & 10K & 7.4m \\
\cmidrule(lr){1-11}

\multirow{5}{*}{\rotatebox{0}{25}}
& 0.01 & 1K  & 36.38 & 0.853 & 47K & 9.0m & 35.41 & 0.928 & 35K & 7.6m \\
& 0.05 & 10K & 36.47 & 0.851 & 32K & 8.6m & 35.29 & 0.928 & 20K & 7.6m \\
& \cellcolor{gray!20}0.05 & \cellcolor{gray!20}30K & \cellcolor{gray!20}36.48 & \cellcolor{gray!20}0.851 & \cellcolor{gray!20}26K & \cellcolor{gray!20}8.8m &
  \cellcolor{gray!20}35.29 & \cellcolor{gray!20}0.927 & \cellcolor{gray!20}16K & \cellcolor{gray!20}7.8m \\
& 0.10 & 10K & 36.43 & 0.850 & 22K & 8.3m & 35.17 & 0.925 & 15K & 7.6m \\
& 0.10 & 30K & 36.44 & 0.849 & 22K & 9.0m & 35.13 & 0.925 & 14K & 8.0m \\

\bottomrule
\end{tabular}
\end{table}

\cref{tab:ablation_sparsification_supplementary} presents an analysis of sparsification hyperparameters, fusion radius, and the number of sampled fusion centers across different sparse-view settings. We report 3D PSNR, 3D SSIM, the number of Gaussians, and training time. The chosen parameters are highlighted. 

\subsection{Masking}
In~\cref{tab:ablation_masking_supplementary}, we show an ablation on the use of the soft Otsu mask during 3D error-guided densification. Particularly in sparse-view configurations, the mask acts as a crucial spatial prior, improving reconstruction quality and model compactness. Without it, the model tends to overfit by placing Gaussians in empty space to minimize 2D projection errors, degrading the 3D geometry and inflating model size. The mask constrains densification to the object's volume, focusing model capacity on refining true geometric details.
\begin{table}[ht]
\centering
\caption{Ablation on background masking, comparing performance on real and synthetic datasets across different sparse-view settings for a fixed 20-layer model. Mask improves reconstruction quality (PSNR, SSIM) and leads to a more compact model with fewer primitives ($N$).}
\label{tab:ablation_masking_supplementary}
\footnotesize
\setlength{\tabcolsep}{1pt}
\begin{tabular}{@{}cccccccccc@{}}
\toprule
& & \multicolumn{4}{c}{Real Dataset} & \multicolumn{4}{c}{Synthetic Dataset} \\
\cmidrule(lr){3-6} \cmidrule(lr){7-10}
Views & Mask & PSNR$\uparrow$ & SSIM$\uparrow$ & $N$$\downarrow$ & Time$\downarrow$
               & PSNR$\uparrow$ & SSIM$\uparrow$ & $N$$\downarrow$ & Time$\downarrow$ \\
\midrule

\multirow{2}{*}{\rotatebox{0}{5}}
& without & 28.11 & 0.786 & 15K & 5.0m & 25.52 & 0.766 & 20K & 5.8m \\
& \cellcolor{gray!20}with & \cellcolor{gray!20}28.65 & \cellcolor{gray!20}0.827 & \cellcolor{gray!20}6K & \cellcolor{gray!20}5.6m &
  \cellcolor{gray!20}25.73 & \cellcolor{gray!20}0.794 & \cellcolor{gray!20}11K & \cellcolor{gray!20}6.0m \\
\cmidrule(lr){1-10}

\multirow{2}{*}{\rotatebox{0}{10}}
& without & 32.54 & 0.856 & 16K & 5.4m & 29.16 & 0.840 & 20K & 5.8m \\
& \cellcolor{gray!20}with & \cellcolor{gray!20}33.05 & \cellcolor{gray!20}0.890 & \cellcolor{gray!20}9K & \cellcolor{gray!20}6.7m &
  \cellcolor{gray!20}29.43 & \cellcolor{gray!20}0.858 & \cellcolor{gray!20}14K & \cellcolor{gray!20}6.8m \\
\cmidrule(lr){1-10}

\multirow{2}{*}{\rotatebox{0}{15}}
& without & 34.23 & 0.885 & 18K & 5.5m & 30.90 & 0.870 & 20K & 5.8m \\
& \cellcolor{gray!20}with & \cellcolor{gray!20}34.65 & \cellcolor{gray!20}0.903 & \cellcolor{gray!20}10K & \cellcolor{gray!20}7.0m &
  \cellcolor{gray!20}31.14 & \cellcolor{gray!20}0.882 & \cellcolor{gray!20}15K & \cellcolor{gray!20}7.3m \\
\cmidrule(lr){1-10}

\multirow{2}{*}{\rotatebox{0}{25}}
& \cellcolor{gray!20}without & \cellcolor{gray!20}36.57 & \cellcolor{gray!20}0.855 & \cellcolor{gray!20}33K & \cellcolor{gray!20}6.5m &
  \cellcolor{gray!20}33.46 & \cellcolor{gray!20}0.912 & \cellcolor{gray!20}24K & \cellcolor{gray!20}5.7m \\
& with & 36.46 & 0.851 & 26K & 8.7m & 33.39 & 0.913 & 21K & 8.0m \\

\bottomrule
\end{tabular}
\end{table}

\subsection{Tomographic solver}
\label{sec:tomographic_solver}
\cref{tab:ablation_solver} shows that the three solvers lead to comparable final reconstruction accuracy. We adopt CGLS as the default solver, since it requires less computational time.
\begin{table}[ht]
\centering
\footnotesize
\caption{Comparison of unconstrained tomographic solvers for 3D error map reconstruction across different sparse-view settings. CGLS achieves comparable reconstruction quality at lower computational cost.}
\label{tab:ablation_solver}
\footnotesize
\setlength{\tabcolsep}{2pt}
\begin{tabular}{@{}cc cccc cccc@{}}
\toprule
& & \multicolumn{4}{c}{Real Dataset} & \multicolumn{4}{c}{Synthetic Dataset} \\
\cmidrule(lr){3-6} \cmidrule(lr){7-10}
Views & Solver & PSNR$\uparrow$ & SSIM$\uparrow$ & Time$\downarrow$ & & PSNR$\uparrow$ & SSIM$\uparrow$ & Time$\downarrow$ & \\
\midrule

\multirow{3}{*}{5}
& \cellcolor{gray!20}CGLS    & \cellcolor{gray!20}28.59 & \cellcolor{gray!20}0.828 & \cellcolor{gray!20}5.7m & \cellcolor{gray!20} &
  \cellcolor{gray!20}27.30 & \cellcolor{gray!20}0.812 & \cellcolor{gray!20}6.0m & \cellcolor{gray!20} \\
& SART    & 28.59 & 0.819 & 7.6m & & 27.27 & 0.811 & 7.9m & \\
& SART-TV & 28.65 & 0.820 & 14.7m & & 27.23 & 0.810 & 14.7m & \\
\cmidrule(lr){1-10}

\multirow{3}{*}{10}
& \cellcolor{gray!20}CGLS    & \cellcolor{gray!20}33.63 & \cellcolor{gray!20}0.892 & \cellcolor{gray!20}6.5m & \cellcolor{gray!20} &
  \cellcolor{gray!20}30.93 & \cellcolor{gray!20}0.873 & \cellcolor{gray!20}6.7m & \cellcolor{gray!20} \\
& SART    & 33.31 & 0.886 & 9.4m & & 30.79 & 0.869 & 9.7m & \\
& SART-TV & 33.54 & 0.891 & 22.1m & & 30.71 & 0.868 & 22.4m & \\
\cmidrule(lr){1-10}

\multirow{3}{*}{15}
& \cellcolor{gray!20}CGLS    & \cellcolor{gray!20}35.47 & \cellcolor{gray!20}0.908 & \cellcolor{gray!20}7.1m & \cellcolor{gray!20} &
  \cellcolor{gray!20}32.86 & \cellcolor{gray!20}0.897 & \cellcolor{gray!20}7.3m & \cellcolor{gray!20} \\
& SART    & 35.36 & 0.907 & 11.4m & & 32.81 & 0.896 & 11.3m & \\
& SART-TV & 35.35 & 0.907 & 29.5m & & 32.57 & 0.892 & 29.6m & \\
\cmidrule(lr){1-10}

\multirow{3}{*}{25}
& \cellcolor{gray!20}CGLS    & \cellcolor{gray!20}36.52 & \cellcolor{gray!20}0.849 & \cellcolor{gray!20}8.6m & \cellcolor{gray!20} &
  \cellcolor{gray!20}35.27 & \cellcolor{gray!20}0.927 & \cellcolor{gray!20}7.9m & \cellcolor{gray!20} \\
& SART    & 36.58 & 0.846 & 16.0m & & 35.24 & 0.927 & 14.8m & \\
& SART-TV & 36.51 & 0.846 & 44.8m & & 35.29 & 0.927 & 44.0m & \\

\bottomrule
\end{tabular}
\end{table}

\subsection{Layer selection} 
We investigated several layer selection strategies aimed at reducing computational cost by selectively updating subsets of layers. These included boosting-like approaches, such as training only the newest layer or optimizing a sliding window of recent layers. Specifically, we consider: (i) training only the newest layer; (ii) training the last $k$ layers; (iii) probabilistically growing a contiguous chain of recent layers; and (iv) independently sampling older layers with decaying probability. As shown in Table~\ref{tab:ablation_freeze_supplementary}, joint optimization of all layers consistently yielded superior results. We attribute this to the need for global coherence: freezing earlier layers prevents them from adapting to the details introduced by new layers.
\begin{table}[ht]
\centering
\caption{Ablation on layer training strategies for a 20-layer model under the 10-view setting. The superior full-training strategy is highlighted.}
\label{tab:ablation_freeze_supplementary}
\footnotesize
\setlength{\tabcolsep}{1pt}
\begin{tabular}{@{}lcccccccc@{}}
\toprule
& \multicolumn{4}{c}{Real Dataset} & \multicolumn{4}{c}{Synthetic Dataset} \\
\cmidrule(lr){2-5} \cmidrule(lr){6-9}
Strategy & PSNR$\uparrow$ & SSIM$\uparrow$ & $N$$\downarrow$ & Time$\downarrow$ & PSNR$\uparrow$ & SSIM$\uparrow$ & $N$$\downarrow$ & Time$\downarrow$ \\
\midrule

Train last layer  & 32.28 & 0.873 & 20K & 6.9m & 28.98 & 0.841 & 24K & 7.3m \\
Train last 2 layers & 32.41 & 0.876 & 18K & 6.8m & 29.05 & 0.844 & 23K & 7.5m \\
Train last 3 layers & 32.41 & 0.878 & 17K & 6.7m & 29.04 & 0.844 & 23K & 7.4m \\
Prob. chain         & 32.64 & 0.880 & 13K & 6.4m & 29.25 & 0.851 & 16K & 7.4m \\
Prob. independent   & 32.66 & 0.878 & 13K & 6.3m & 29.19 & 0.850 & 17K & 7.0m \\
\cellcolor{gray!20}Train all layers & \cellcolor{gray!20}33.02 & \cellcolor{gray!20}0.889 & \cellcolor{gray!20}7K & \cellcolor{gray!20}6.6m &
  \cellcolor{gray!20}29.45 & \cellcolor{gray!20}0.857 & \cellcolor{gray!20}14K & \cellcolor{gray!20}6.8m \\

\bottomrule
\end{tabular}
\end{table}

\section{Statistical Significance Testing}
\label{sec:wilcoxon}

To assess whether the improvement of our method over each baseline in Table 1 (main paper) is statistically significant, we use a paired Wilcoxon signed-rank test. For each view count and baseline, we pair our method against the baseline scene-by-scene across all 23 evaluated scenes, using the per-scene 3D PSNR. We use a non-parametric paired test rather than a paired $t$-test because scenes differ in difficulty, which a rank-based test handles more robustly than a mean/variance-based test. Table~\ref{tab:wilcoxon} reports the resulting $p$-values; all comparisons are significant ($p<0.05$).

\begin{table}[t]
\centering
\footnotesize
\caption{Paired Wilcoxon signed-rank test comparing our method against baseline on 3D PSNR, pooling all 23 real and synthetic scenes per view count. Mean diff.\ is the average per-scene PSNR difference (Ours $-$ baseline, dB). Wins is the number of scenes (out of 23) where our method has higher PSNR. $\dagger$ marks the one case where the baseline outperforms our method.}
\label{tab:wilcoxon}
\begin{tabular}{lccc}
\toprule
Baseline (views) & Mean diff. & Wins & $p$ \\
\midrule
NAF, 5 view            & +0.59 & 18/23 & $<$0.001        \\
NAF, 10 view           & +1.35 & 21/23 & $<$0.001        \\
NAF, 15 view           & +1.79 & 22/23 & $<$0.001        \\
NAF, 25 view           & +1.57 & 20/23 & $<$0.001        \\
\midrule
SAX-NeRF, 5 view       & +0.90 & 21/23 & $<$0.001        \\
SAX-NeRF, 10 view      & +1.59 & 22/23 & $<$0.001        \\
SAX-NeRF, 15 view      & +1.86 & 23/23 & $<$0.001        \\
SAX-NeRF, 25 view      & +1.24 & 18/23 & 0.002           \\
\midrule
R$^{2}$-Gaussian, 5 view   & +2.13   & 23/23 & $<$0.001        \\
R$^{2}$-Gaussian, 10 view  & +2.35   & 22/23 & $<$0.001        \\
R$^{2}$-Gaussian, 15 view  & +1.67   & 20/23 & $<$0.001        \\
R$^{2}$-Gaussian, 25 view  & $-$0.53 & 7/23  & 0.045$^\dagger$ \\
\bottomrule
\end{tabular}
\end{table}

\section{Runtime vs. Dose Trade-off}
\label{sec:runtime_dose}

Cone-beam CT deployment often depends on fast reconstruction, not only on dose reduction. Our method, like the self-supervised, per-scene optimization baselines it is compared against, takes minutes per scan, whereas traditional analytic and iterative solvers complete in seconds. This runtime cost is a property of the entire family of per-scene optimization methods evaluated here, not specific to our architecture.

In settings where reconstruction speed is the primary constraint, a traditional solver run with more views, at correspondingly higher dose, is likely preferable to any of the optimization-based methods in Table~1 (main), including ours. Our method instead targets settings where minimizing dose is the primary constraint and reconstruction can be performed offline, where minutes of computation is an acceptable cost for a substantial reduction in the number of exposures, while achieving higher reconstruction quality than a traditional solver at the same (reduced) dose.

Another option is to use pretrained models (e.g., DIF-Net \cite{lin2023learningdeepintensityfield}), which can offer both low dose and fast inference once trained. This comes at a different cost: such models require a large corpus of related scans for training, and their accuracy depends on how closely the deployment scanner, protocol, and anatomy match that training distribution (an assumption that does not hold for a novel scanner, protocol, or anatomy, which is exactly the single-scene setting).

\section{Additional Qualitative Results}
\label{sec:multi_tissue}

\begin{figure*}[t]
    \centering
    \includegraphics[width=0.9\textwidth]{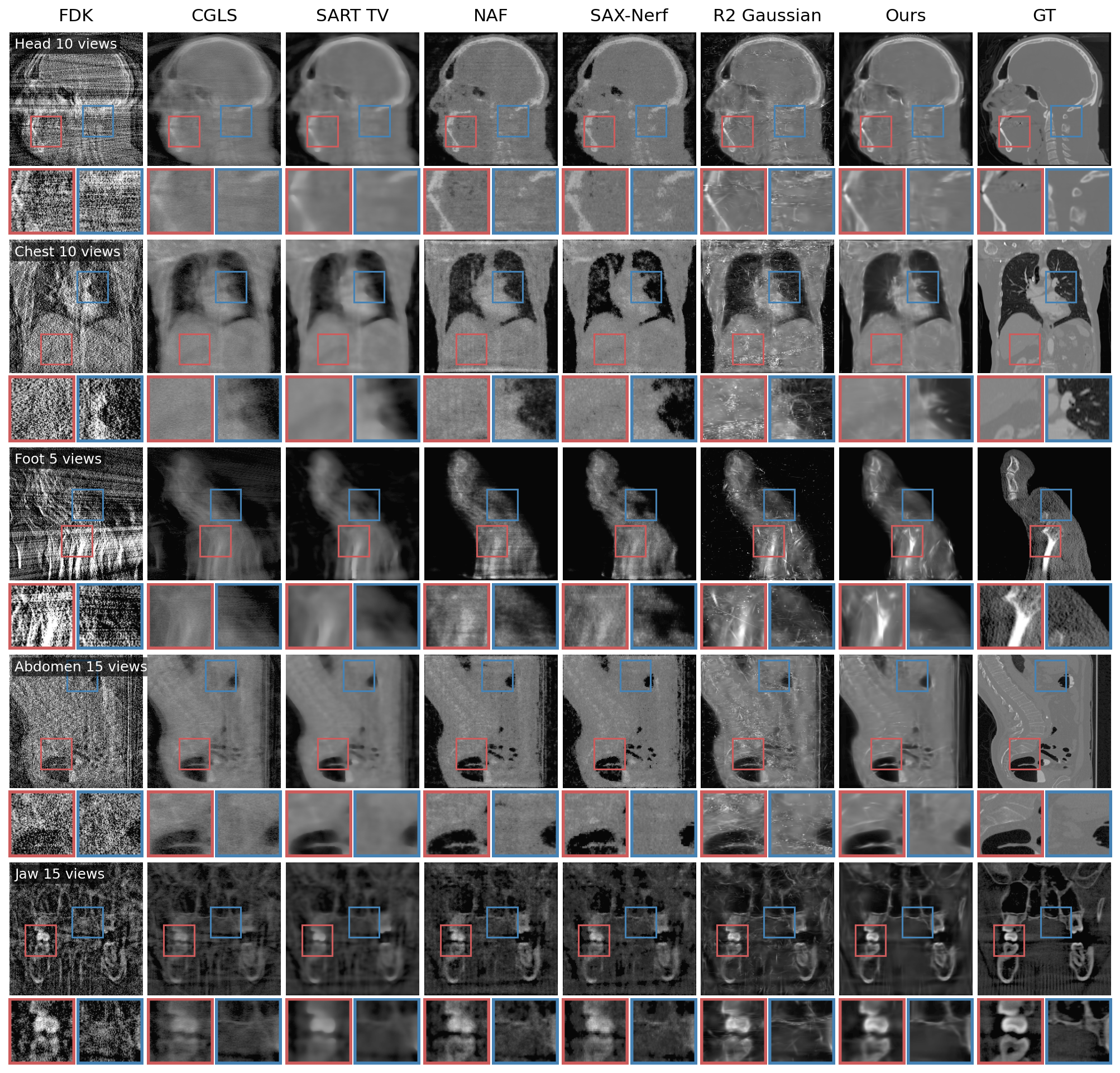}
    \caption{Qualitative reconstruction of multi-tissue anatomical scenes, containing multiple tissue types (bone, soft tissue, air). Zoomed-in patches are provided for a clearer inspection of reconstruction quality.}
    \label{fig:comparison_rec_multi_tissue}
\end{figure*}

Figure~\ref{fig:comparison_rec_multi_tissue} shows reconstructed slices for multi-tissue anatomical scenes (e.g., chest, head).

\end{document}